\documentclass{article}

\usepackage[T1]{fontenc}
\usepackage{microtype}
\usepackage{graphicx}
\usepackage{booktabs}
\usepackage{amsmath}
\usepackage{multirow}
\usepackage{pgfplots}
\pgfplotsset{compat=1.17}
\usepackage{xspace}
\newcommand{\sys}{Floodgate\xspace}

\usepackage{hyperref}

\def\isaccepted{1}\usepackage{mlsys2025}\makeatletter\renewcommand{\Notice@String}{Preprint}\makeatother\hypersetup{pdfauthor={Huibing Dong and David H. C. Du},pdftitle={FloodGate: Request Reordering and Throttled Admission for Offline LLM Batch Inference},pdfsubject={Preprint}}

\usepackage[algo2e,ruled,vlined,linesnumbered]{algorithm2e}
\SetKwComment{Comment}{/* }{ */}
\SetKwIF{If}{ElseIf}{Else}{if}{then}{else if}{else}{end if}
\SetKwFor{For}{for}{do}{end for}
\SetKwFor{While}{while}{do}{end while}

\mlsystitlerunning{Floodgate: Scheduling Offline LLM Batch Inference}

\begin{document}

\twocolumn[
\mlsystitle{Floodgate: Request Reordering and Throttled Admission for Offline LLM Batch Inference}

\begin{mlsysauthorlist}
\mlsysauthor{Huibing Dong}{umn}
\mlsysauthor{David H.C. Du}{umn}
\end{mlsysauthorlist}

\mlsysaffiliation{umn}{University of Minnesota}

\mlsyscorrespondingauthor{Huibing Dong}{dong0198@umn.edu}

\mlsyskeywords{LLM Inference, Offline Batch Inference, Scheduling, vLLM, Arithmetic Intensity}

\vskip 0.3in

\begin{abstract}
Offline LLM batch jobs, such as synthetic data generation, model evaluation, and distillation, submit all their requests at once and care only about throughput, yet engines such as vLLM schedule them with mechanisms built for online serving: first-come-first-served admission, latency-tuned scheduler knobs, and preemption only after the KV cache overflows. We uncover two costs of this mismatch. The admission order leaves sparse pure-decode steps whose arithmetic intensity (AI) is two orders of magnitude below the GPU's ridge point, and the reactive preemption policy wastes up to 20.8\% of all scheduled work recomputing evicted KV state. We present \sys, a scheduler for offline batches that exploits advance knowledge of the whole workload. It sets vLLM's batch size with a closed-form rule within about 1\% of the best, admits long-decode requests first so that every step mixes prefill with decode, and adds an admission gate $E$ that caps the KV footprint of admitted requests before the cache overflows. All three balance AI saturation against wasted recomputation, eliminating preemption entirely is the slowest setting. On ShareGPT requests with Llama-3.1-8B on an A100, \sys finishes 17.8\% faster end to end than vLLM's default, cuts KV recomputation by 83\% over reordering alone, and brings GPU time to 86\% of a compute-saturated ceiling. Across three models (adding Qwen3-8B and Gemma-3-4B) and three chat and math datasets (adding LMSYS-Chat-1M and NuminaMath-CoT), it is up to 19.6\% faster (11.4\% on average) with the same gate fraction. A looser gate gives the 8B models 17\% on long-prompt arXiv.
\end{abstract}
]

\printAffiliationsAndNotice{}

\section{Introduction}
\label{sec:intro}

Not all LLM inference is interactive. A large and growing fraction of it runs \emph{offline}: generating synthetic data for model training~\cite{wang2023selfinstruct}, knowledge distillation, which runs a teacher model over a dataset to collect per-token log-probabilities as training targets for a smaller model, large-scale annotation and document processing, and model evaluation with an LLM as the judge~\cite{zheng2023judging}. Such throughput-oriented workloads are widely deployed in industry~\cite{su2025seesaw} and consume substantial GPU-hours~\cite{hamadanian2025glinthawk,zheng2024batchllm}. Each submits a fixed, fully known set of requests as one batch job with one objective: finish the batch as fast as possible (maximize throughput, equivalently minimize the \emph{makespan}), with no per-request latency deadline and no arrival process to react to.

We study inference on a single GPU that holds the model weights (Section~\ref{sec:discussion} discusses multi-GPU deployments). Each request goes through a \emph{prefill} phase, which processes the prompt in parallel and is usually compute-bound, and a \emph{decode} phase, which generates one token at a time and is typically memory-bound. Both share the KV cache, whose capacity $G$ is what remains of HBM after the weights, activations, and runtime overhead. A scheduler must therefore pack compute-bound and memory-bound work into the same step, so that per-step arithmetic intensity (AI) stays high, and keep the total KV footprint below $G$, so that no admitted request is preempted and has its entire KV cache (prompt \emph{and} generated tokens) rebuilt.

vLLM~\cite{kwon2023vllm} schedules this with \emph{continuous batching}~\cite{yu2022orca}: at every step it advances each request in a \emph{running queue} by one decode token or one prefill chunk and admits requests from the front of a \emph{waiting queue} into the freed capacity. Three knobs govern the loop: the maximum batch size $B$, the per-step token budget $S$, and the chunked-prefill threshold $L$. Their defaults come from latency-sensitive online serving. Preemption is \emph{reactive}: the scheduler admits until the cache physically overflows and then evicts the most recently admitted request. This suits online serving, where output lengths are unknown and admitting eagerly keeps time-to-first-token low. In an offline batch, however, the waiting queue never empties, so the scheduler runs at the cache limit for the whole run, and every eviction discards the victim's full KV state.

\begin{figure}[t]
\centering
\begin{tikzpicture}
\begin{axis}[
    width=0.97\columnwidth, height=3.9cm,
    ybar, bar width=30pt,
    ymin=0, ymax=2950,
    ylabel={End-to-end time (s)}, ylabel style={font=\small},
    symbolic x coords={fcfs,dd,ddE},
    xtick=data,
    xticklabels={{vLLM default\\(FCFS order)},{Reordering\\(\texttt{decode\_desc})},{Reordering $+\,E^\star$\\(\sys)}},
    xticklabel style={font=\footnotesize, align=center},
    yticklabel style={font=\footnotesize},
    nodes near coords, nodes near coords style={font=\footnotesize},
    point meta=explicit symbolic,
    enlarge x limits=0.25,
    axis lines*=left, ymajorgrids, grid style={gray!25},
    clip=false,
]
\addplot[fill=gray!55, draw=black] coordinates {
    (fcfs,2591)[2{,}591 s]
    (dd,2375)[2{,}375 s]
    (ddE,2129)[2{,}129 s]
};
\node[font=\scriptsize, align=center] at (axis cs:fcfs,700) {1.55M\\preempt.\\min AI 0.9};
\node[font=\scriptsize, align=center] at (axis cs:dd,700) {3.96M\\preempt.\\min AI 79};
\node[font=\scriptsize, align=center] at (axis cs:ddE,700) {0.66M\\preempt.\\min AI 21};
\end{axis}
\end{tikzpicture}
\caption{Reordering and throttled admission finish an offline batch 17.8\% faster than vLLM's default. Bars show end-to-end time; inside labels give preempted tokens and the minimum per-step AI. Reordering lifts the minimum per-step AI out of the pure-decode valley but more than doubles preempted tokens; the $E$ gate removes 83\% of them. 40{,}000 ShareGPT requests, Llama-3.1-8B, one A100-PCIe-40GB.}
\label{fig:teaser}
\end{figure}
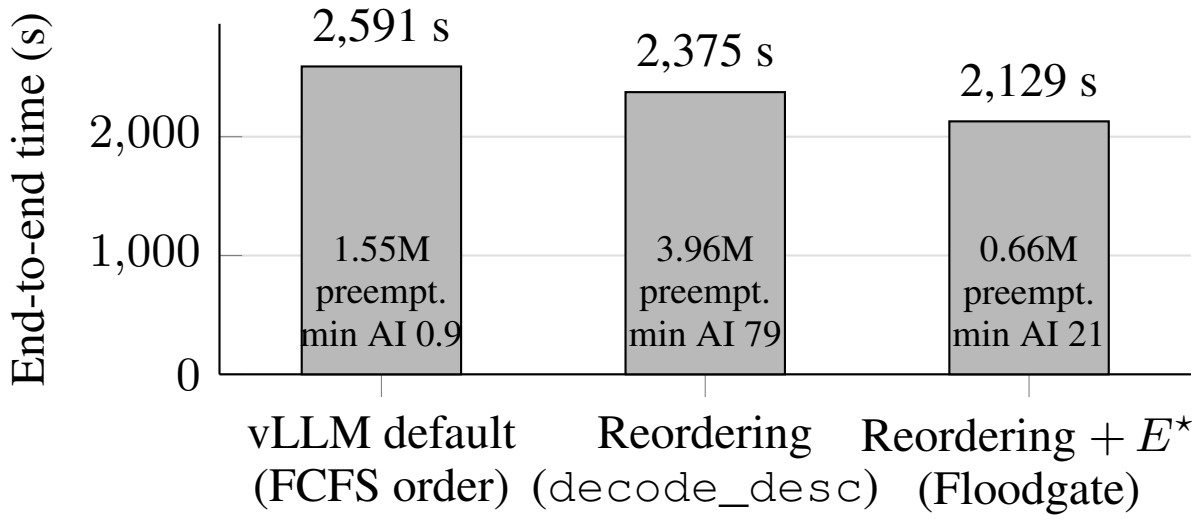

Figure~\ref{fig:teaser} shows what this costs on 40{,}000 ShareGPT requests with Llama-3.1-8B on an A100. vLLM's default takes 2{,}591~s, and its GPU time alone reaches only 68\% of a compute-saturated ceiling. Knowing the whole workload in advance should let a scheduler do better, but exploiting that knowledge faces three challenges. \emph{First, the knobs have no offline guidance.} How to set $B$, $S$, and $L$ for a throughput-only job has not been studied systematically, and a mis-tuned configuration can cost up to $2\times$~\cite{agrawal2024vidur}. \emph{Second, admission order shapes per-step AI.} Prompt and decode lengths in ShareGPT each span more than two orders of magnitude, a documented property of production traces~\cite{wang2024burstgpt}. When similar requests finish prefill together and decode in lock-step, the run drains into sparse pure-decode steps (\emph{valleys}) with AI near 1~FLOP/Byte, two orders of magnitude below the A100's ridge point. \emph{Third, $B$ throttles admission only coarsely.} It caps the \emph{number} of running requests, whereas what fills the cache is their total \emph{token} footprint: set $B$ low and steps run at low AI, and set it high and heavy request mixes overflow the cache. The fastest ordering we find spends 20.8\% of all scheduled work recomputing evicted KV state.

To address these challenges, we present \sys, a scheduler for offline batch inference built inside vLLM. The key insight is that all three decisions trade the same two costs: admitting more concurrent work raises AI, but admitting too much makes preempted requests recompute their KV state, and the best point keeps some preemption rather than none. \sys sets $B$ with a closed-form rule, admits requests in decode-length-descending order (\texttt{decode\_desc}) so that every step contains decode work to mix with new prefills, and adds a soft cap $E$ on the KV footprint of admitted requests that stops admission \emph{before} the cache overflows. Setting $E = 0$ recovers upstream vLLM. The closest work, Seesaw~\cite{su2025seesaw}, also targets offline throughput but re-shards parallelism across GPUs between phases. \sys instead changes which requests share a step, and the two are complementary. BatchLLM~\cite{zheng2024batchllm} reorders offline batches to share prefixes, not to raise per-step AI. We make three contributions:

\begin{enumerate}
    \item \textbf{A systematic study of $B$, $S$, and $L$} (Section~\ref{sec:param-study}). Only $B$ must track the workload, and the rule $B = \alpha \cdot G / \bar{\ell}$ ($\alpha \approx 1.5$, $\bar{\ell}$ the mean request length) lands within about 1\% of the high-throughput plateau without a grid search. $S$ stops binding once it exceeds the per-step demand, and restricting $L$ lowers throughput by up to 20\%.

    \item \textbf{Decode-length-descending reordering} (Section~\ref{sec:reordering}). Of thirteen orderings, \texttt{decode\_desc} cuts GPU time by 9.1\% relative to FCFS, beats shortest-job-first with exact lengths, and is the only one whose minimum per-step AI stays well above the valley (78.7 vs.\ 0.9). It needs only a coarse predicted ranking of decode lengths~\cite{zheng2023response,jin2024s3}.

    \item \textbf{The $E$ admission gate} (Section~\ref{sec:e-param}). One extra inequality test per waiting-queue iteration cuts GPU time by a further 12.3\% and preemption by 83\%, while driving preemption to zero is slower than no gate. Together, \sys finishes the batch 17.8\% faster end to end than vLLM's default, 19.6\% on Qwen3-8B, and brings GPU time to 86\% of the ceiling (Section~\ref{sec:evaluation}).
\end{enumerate}

\section{Background}
\label{sec:background}
\label{sec:roofline}
\label{sec:output-predictor}

\textbf{Prefill and decode.} The \emph{prefill phase} processes the whole prompt in one pass to populate the Key-Value (KV) cache, the attention state reused during generation. All prompt tokens flow through the model together, so prefill is usually \emph{compute-bound}, and it ends when the first output token is generated. The \emph{decode phase} then generates one token per step per request. Each decode step loads the full model weights and every cached KV entry from HBM to produce a single token per request, so decode is \emph{memory-bound}. A request's KV cache grows by one entry per generated token and is freed only when the request finishes. \emph{Chunked prefill} advances a long prompt by at most $L$ tokens per step, interleaving it with other requests' decode work~\cite{agrawal2024sarathi}.

\textbf{Continuous batching.} Instead of running a fixed group of requests to completion, the scheduler makes admission decisions every step~\cite{yu2022orca}. It holds a \textbf{running queue} $\mathcal{R}$ of requests already prefilling or decoding and a \textbf{waiting queue} $\mathcal{W}$ of requests not yet started, chooses each request's token count for the step (one for a decoding request, up to its remaining prompt or $L$ for a prefilling request), and frees the KV cache of any request that finished.

\textbf{vLLM scheduling parameters.} We refer to them by single letters. \textbf{$G$} is the number of tokens whose KV cache fits in HBM, fixed by the deployment ($G \approx 140{,}800$ for Llama-3.1-8B on our A100-PCIe-40GB). \textbf{$B$} (batch size) caps $|\mathcal{R}|$. \textbf{$S$} (token budget~\cite{pan2025survey}) caps the new tokens, prefill plus decode, scheduled in one step. \textbf{$L$} (chunked-prefill threshold) caps the prefill tokens of one request per step. Unset, it lets a request prefill its whole prompt in one step, subject to $S$. \textbf{$T_{\text{live}}$} is the sum of computed tokens over all unfinished requests, i.e., the KV footprint at the start of a step. vLLM does not expose it as a knob, and the $E$ gate of Section~\ref{sec:e-param} caps it.

\textbf{Preemption.} When the KV cache would exceed $G$, vLLM evicts the most recently admitted request and returns it to $\mathcal{W}$. Eviction discards the request's full KV cache, so on resumption its prompt and every token it had already generated must be re-prefilled, although the generated text itself is kept. The \emph{preempted tokens} we report count exactly this re-prefill work, which we call the \emph{preemption tax}.

\textbf{Scheduling step.} Algorithm~\ref{alg:vllm_sched} (Appendix~\ref{app:vllm-step}) visits $\mathcal{R}$ first and then $\mathcal{W}$ under the same rules, admitting new requests until $B$ or $S$ is exhausted and preempting the latest admission if the KV usage exceeds $G$. Section~\ref{sec:e-param} adds one test that gates the waiting-queue half \emph{before} the cache overflows.

\textbf{Roofline model.}
The roofline model~\cite{williams2009roofline} expresses achievable throughput as a function of \emph{arithmetic intensity} (AI), the ratio of FLOPs to bytes moved between HBM and the compute units:
\begin{equation}
\label{eq:roofline}
\text{throughput} \;=\; \min(\text{AI} \times \text{HBM bandwidth},\ \text{peak FLOP/s}).
\end{equation}
Below the \emph{ridge point} $\text{AI}^\star$, throughput grows linearly with AI (memory-bound), and above it throughput saturates at peak compute. For an A100-40GB with BF16 Tensor Cores, $\text{AI}^\star = 312~\text{TFLOP/s} \,/\, 1555~\text{GB/s} \approx 200$~FLOPs/Byte.

\textbf{Output length prediction.}
Only prompt lengths are known in advance, so reordering by decode length relies on an output length predictor, a well-studied problem (Section~\ref{sec:related}). Our reordering needs only the \emph{relative ranking} of decode lengths, and the $B$ rule needs only the workload mean. Section~\ref{sec:sensitivity} measures the cost of predictor noise.

\section{Performance Model: Arithmetic Intensity Analysis}
\label{sec:perf-model}

That per-step throughput on a roofline machine is governed by AI is standard hardware-utilization analysis, not a contribution of this work. What we need to know is narrower: whether per-step AI, computed from the batch composition alone without running the GPU, tracks measured throughput well enough to explain why one schedule beats another. In short, AI is useful for comparing schedules but not for predicting their exact throughput, so we use it only to compare schedules and confirm every comparison with measured end-to-end time.

\subsection{Per-Step AI Formula}
\label{sec:ai-formula}

Consider a scheduling step with running queue $\mathcal{R}$. For request $i$, let $t_i$ be the tokens scheduled in this step and $c_i$ its previously cached context length, and write $T_{\text{step}} = \sum_i t_i$ and $C_{\text{sum}} = \sum_i c_i$. Projection and MLP FLOPs are proportional to $T_{\text{step}}$ and attention FLOPs to $t_i c_i + t_i(t_i-1)/2$ per request. Bytes are the model weights, loaded once, plus $B_{kv}$ per cached and newly scheduled token. Per-layer factors cancel in the ratio:
\begin{equation}
\label{eq:ai}
\text{AI}_{\text{step}} = \frac{(E_1 + E_2)\,T_{\text{step}} + E_3 \sum_{i \in \mathcal{R}} \left( t_i c_i + \frac{t_i(t_i - 1)}{2} \right)}{B_w + B_{kv} \cdot (C_{\text{sum}} + T_{\text{step}})}.
\end{equation}
For Llama-3.1-8B in BF16, $E_1 + E_2 = 4.36 \times 10^{8}$~FLOPs of projection and MLP work per token, $E_3 = 16{,}384$~FLOPs per token-context pair, $B_w = 4.87 \times 10^{8}$~bytes of weights per layer, and $B_{kv} = 4{,}096$~bytes of KV cache per token per layer. Every input is known to the scheduler before the step runs.

\subsection{Calibration and Validation}
\label{sec:ai-throughput}
\label{sec:ai-validation}

To convert a step's AI into a throughput, Equation~\ref{eq:roofline} needs two hardware values, the ridge point and the peak throughput. Instead of taking them from the spec sheet, we fit them to measurements. We instrumented vLLM to record, for every step, the tokens scheduled, the cached tokens per request, the number of requests, and the step time measured around a synchronized forward pass. Six controlled workloads, from bulk long-prompt prefill to short-prompt long-decode, give 44{,}280 steps spanning AI from 0.9 to $2 \times 10^4$~FLOPs/Byte. Fitting $\min(\text{slope} \cdot \text{AI},\ \text{peak})$ to the 33{,}341 steps with at least 16 requests (below that, fixed per-step cost rather than the roofline sets the rate) gives a peak of 10{,}748~token/s and an empirical ridge point of $\approx 144$~FLOPs/Byte:
\begin{equation}
\label{eq:throughput}
\text{throughput}(\text{AI}) = \min\!\left(\tfrac{\text{AI}}{144} \times 10{,}748,\ 10{,}748\right) \text{ token/s}.
\end{equation}
Both constants fall below their spec-derived counterparts (ridge $\approx$200, peak $\approx$13{,}000~token/s), because real steps carry overheads that a bare FLOPs/bytes ratio does not model.

\begin{figure}[t]
\centering
\includegraphics[width=\columnwidth]{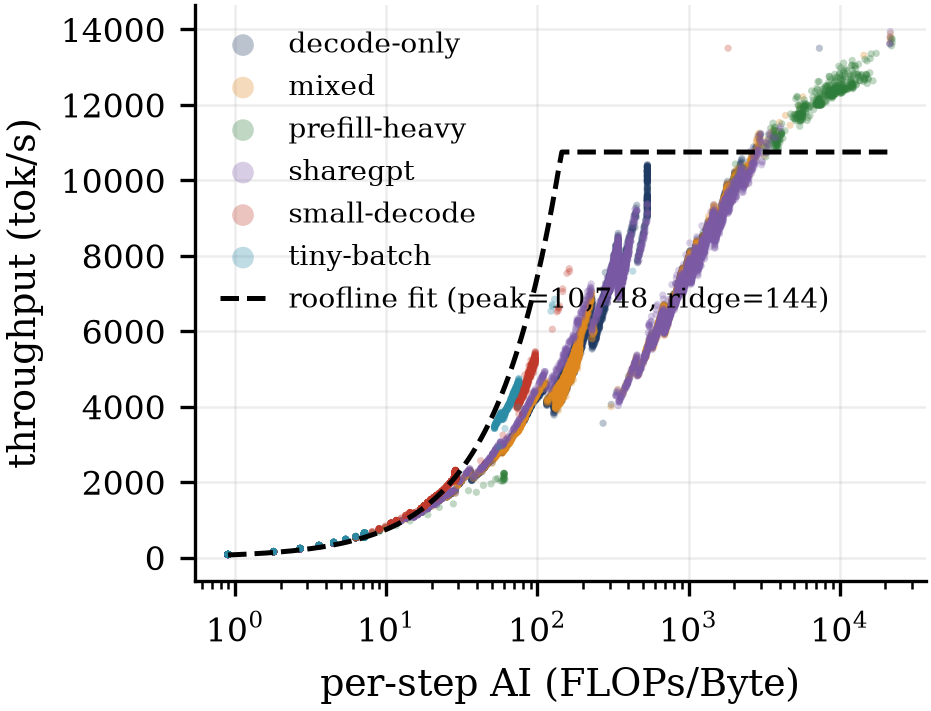}
\caption{Measured throughput versus per-step AI for 44{,}280 steps, with the fitted roofline of Equation~\ref{eq:throughput}. The fit is accurate below $\text{AI}\approx20$, overpredicts at intermediate AI, and underpredicts above $\text{AI}\approx3{,}000$. Llama-3.1-8B, A100-PCIe-40GB.}
\label{fig:ai-scatter}
\end{figure}

Figure~\ref{fig:ai-scatter} shows three patterns. (1)~Below $\text{AI} \approx 20$, steps from all six workloads lie on the fitted line. These are memory-bound steps with few requests, including the sparse pure-decode steps (the \emph{valleys}) that Section~\ref{sec:reordering} identifies as the bottleneck of a poor ordering. (2)~Between the ridge point and $\text{AI} \approx 3{,}000$, the fit predicts 10{,}748~token/s, but measured steps deliver 2{,}000--10{,}000~token/s. Even steps at $\text{AI} \approx 300$ range from 4{,}000 to 7{,}000, so which requests make up the step matters too. (3)~Above $\text{AI} \approx 3{,}000$, measured throughput rises to $\approx$13{,}800~token/s, so the fitted peak is a typical sustained rate, not a hardware limit. Overall, the Spearman rank correlation is 0.65 and the median absolute percentage error is 46\%. The error is systematic in concurrency (Appendix~\ref{app:ai}): AI understates throughput by 15--25\% at 1--8 requests and overstates it by $2$--$2.5\times$ at the 100--500-request batches we run, because per-sequence work (bookkeeping, kernel launches, attention metadata) grows with the request count without adding FLOPs.

\textbf{Takeaway: AI can tell which schedule is faster, but not how fast it runs.} We therefore compare schedules by their \emph{lowest} per-step AI rather than their average. The lowest-AI steps are sparse decode-only steps, which fall in the range where the fit is accurate, and this minimum tracks measured makespan while the average does not (Section~\ref{sec:decode-desc-analysis}). Every number we report is measured, never computed from AI.

\subsection{Four Properties of Per-Step AI}
\label{sec:ai-observations}

Four properties of Equation~\ref{eq:ai} shape the later design decisions. Each compares one step composition with another, the kind of claim AI supports, using request counts and context lengths from our runs.

\textbf{(1) In a decode-only step, AI grows with the number of requests.} Each request contributes one token ($t_i = 1$), so FLOPs grow with the request count, while the bytes are dominated by the weights, loaded once per step however many requests share them. With a 200-token context, 1 request gives $\text{AI} = 0.9$, 16 give 14, 128 give 95, and 372 give 206. A decode-only step is low-AI only when few requests are running, and that is the worst step a scheduler can produce.

\textbf{(2) A single prefilling request is enough to make a step compute-bound.} Prefill attention FLOPs grow as $t_i^2/2$ while bytes grow linearly in $t_i$, so one request prefilling 256 tokens reaches $\text{AI} = 230$, above the empirical ridge point of 144 (161 tokens suffice). DistServe reports the same at 13B scale~\cite{zhong2024distserve}.

\textbf{(3) Prefill should be spread across the run.} At a fixed 512 tokens per step, AI falls as the mix shifts from prefill to decode: 462 for one prefill, 322 for half prefill and half decode, 248 for all decode. The workload fixes the total of each, so the scheduler should not use up prefill early and leave a decode-only tail. \emph{This is why the reordering of Section~\ref{sec:reordering} works}, and WindServe exploits the same effect~\cite{feng2025windserve}.

\textbf{(4) Longer cached context $c_i$ lowers AI as decoding progresses.} Each cached token adds $B_{kv}$ bytes of KV reads but only $E_3 t_i$ FLOPs, so the same 372-request decode-only step falls from $\text{AI} = 254$ at a 100-token context to 150 at 400 tokens and 59 at 1{,}600. A batch that keeps decoding without admitting new prefills loses AI step by step, the failure mode an over-tight $E$ gate must avoid (Section~\ref{sec:e-sweep}).

\section{Parameter Study: Selecting $B$, $S$, and $L$}
\label{sec:param-study}

We use 40{,}000 ShareGPT requests (mean prompt 222, mean decode 197, mean total $\bar{\ell} = 419$ tokens) on an NVIDIA A100-PCIe-40GB running Llama-3.1-8B ($G \approx 140{,}800$ tokens). When studying one parameter, we set the other two so that they do not bind ($S = 30{,}000$ and $L$ unspecified for $B$; $B = 600$ for $S$ and $L$). Appendix~\ref{app:param} gives the full $L$ table and further observations. In Sections~\ref{sec:param-study}--\ref{sec:e-param}, \ref{sec:sensitivity}, and \ref{sec:eval-synthetic}, \emph{makespan} is the batch's GPU time, the sum of per-step forward-pass times, which isolates a schedule's effect on the GPU from CPU-side scheduling and sampling. Section~\ref{sec:evaluation} also reports end-to-end time.

\subsection{Batch Size $B$}
\label{sec:param-B}

\begin{table}[t]
\caption{Effect of the batch size $B$ (FCFS order, $S{=}30{,}000$, $L{=}\infty$, 40{,}000 ShareGPT requests). Throughput plateaus at $B{=}600$--$1{,}000$ while preempted tokens keep growing. Util.\ = average running-queue size$/B$, Preempt.\ = preempted tokens, AI in FLOPs/Byte.}
\label{tab:batch-size}
\centering
\footnotesize\setlength{\tabcolsep}{2.5pt}
\resizebox{\columnwidth}{!}{%
\begin{tabular}{@{}rrrrrrrr@{}}
\toprule
$B$ & Steps & Avg $|\mathcal{R}|$ & Util. & Tokens & Preempt. & Tput (token/s) & Avg AI \\
\midrule
100  & 70.6k & 99  & 0.99 & 16.70M & 0     & 6,454 & 188 \\
150  & 53.4k & 148 & 0.98 & 16.70M & 0     & 6,801 & 280 \\
200  & 40.2k & 196 & 0.98 & 16.70M & 0     & 6,993 & 371 \\
250  & 32.4k & 244 & 0.97 & 16.70M & 0     & 6,959 & 461 \\
350  & 23.4k & 337 & 0.96 & 16.73M & 0.02M & 6,933 & 637 \\
400  & 21.4k & 368 & 0.92 & 17.71M & 1.10M & 7,617 & 735 \\
600  & 21.2k & 372 & 0.62 & 18.15M & 1.56M & 7,983 & 760 \\
800  & 21.9k & 361 & 0.45 & 18.23M & 1.66M & 8,037 & 740 \\
1000 & 23.1k & 342 & 0.34 & 18.31M & 1.77M & 8,059 & 704 \\
1200 & 24.4k & 323 & 0.27 & 18.41M & 1.89M & 8,054 & 669 \\
1400 & 26.0k & 303 & 0.22 & 18.46M & 1.98M & 8,006 & 631 \\
\bottomrule
\end{tabular}}
\end{table}

Table~\ref{tab:batch-size} varies $B$ from 100 to 1{,}400. \textbf{Up to $B = 250$, $B$ binds.} The running queue fills 97--99\% of $B$, nothing is preempted, and throughput rises from 6{,}454 to 6{,}993~token/s as more requests share each weight load. \textbf{From $B = 350$, $G$ binds.} Preemption appears and grows quickly (1.56M tokens, 9.4\% of total work, at $B = 600$), and at $B = 1{,}400$ only 22\% of $B$ is used. Past $B = 600$ the average running queue even \emph{shrinks}, from 372 to 303 at $B = 1{,}400$, because preempted requests must re-prefill their whole context, and this churn lowers the number of active requests.

\textbf{A small amount of preemption is the optimum, not zero.} \emph{Effective} throughput, which counts only tokens that are not later preempted, peaks at $B = 600$--$800$ (7{,}296--7{,}307~token/s) with 8--9\% of scheduled work preempted, \emph{above} the largest preemption-free setting ($B = 200$, 6{,}993~token/s). Moving from $B = 200$ to $600$ more than doubles the average AI (371 $\to$ 760), and this gain outweighs re-prefilling 1.56M preempted tokens. Past the optimum, preemption keeps growing, AI falls, and throughput declines. The same saturation-versus-recomputation tradeoff recurs for ordering (Section~\ref{sec:reordering}) and admission (Section~\ref{sec:e-param}).

\textbf{Takeaway: set $B = \alpha \cdot G / \bar{\ell}$ with $\alpha \in [1.0, 1.5]$. $\alpha > 1$ deliberately admits some preemption.}
\begin{equation}
\label{eq:B-heuristic}
B \;=\; \alpha \cdot G / \bar{\ell}.
\end{equation}
$\alpha = 1.0$ is the largest $B$ at which every request fits in the cache if all are at the mean length, the onset of preemption, and $\alpha = 1.5$ overshoots it to buy the AI gain above. For ShareGPT, $B = 1.5 \times 140{,}848 / 419 \approx 504$, just below the flat 600--1{,}000 plateau and within about 1\% of its ceiling, close enough that the gap does not justify a grid search.

\subsection{Token Budget $S$ and Chunked-Prefill Threshold $L$}
\label{sec:param-S}
\label{sec:param-L}

\textbf{$S$ only needs to exceed the per-step demand.} With $B = 600$, only the first 1--4 steps (the initial bulk prefill) schedule close to $S = 30{,}000$ tokens. In steady state a step needs one token per decoding request plus a few prefill chunks, under 2{,}000 tokens. Reducing $S$ to 1{,}500 cuts throughput by $\sim$4\% and to 500 by $\sim$21\%. Above 2{,}000, $S$ has no effect, and it never affects preemption, which depends on the KV footprint. Setting $S \geq B \times \max(\text{prompt length})$ covers the worst case in which every running request is prefilling.

\textbf{$L$ should be left unspecified for offline batch inference.} Lowering $L$ from $\infty$ to 50 raises preempted tokens from 1.56M to 5.01M ($3.2\times$) and lowers effective throughput from 7{,}296 to 5{,}774~token/s, even though the average AI rises from 760 to 889 (Table~\ref{tab:L-effect}, Appendix~\ref{app:param}). The cause is running-queue overcommitment: a small $L$ spreads each long prompt over many steps (20 steps for a 1{,}000-token prompt at $L = 50$), during which the request holds a running slot and accumulates KV cache while the scheduler keeps admitting, so the cache overflows more often. $L$ bounds tail time-to-first-token in online serving~\cite{agrawal2024sarathi}, but for an offline batch it only adds preemption.

\section{Request Reordering}
\label{sec:reordering}

With $B = 600$, $S = 30{,}000$, and $L = \infty$ fixed (with 40{,}000 ShareGPT requests, this is the \emph{default setting} for the rest of the paper), the remaining choice is the order of the waiting queue. The scheduler admits from its front, so the order decides which requests are active together, and therefore the per-step AI, the KV pressure, and the preemption volume.

\textbf{Why order matters.}
\label{sec:why-order}
Requests adjacent in $\mathcal{W}$ are admitted within a few steps of each other and overlap for the rest of their lifetimes. If a stretch of $\mathcal{W}$ holds requests with similar prompt \emph{and} decode lengths, they finish prefill together, decode in lock-step, and finish together, leaving sparse decode-only steps behind: by property~(1) of Section~\ref{sec:ai-observations}, the worst steps a scheduler can produce. A long-decode request, in contrast, contributes one decode token to every step for a long time, and that decode work mixes with whatever prefill arrives later. A good ordering should therefore (i) guarantee decode work in every step, (ii) stagger request lifetimes so that prefill completions are spread out, and (iii) keep the peak KV footprint of co-active requests below $G$.

\subsection{Thirteen Orderings on the Same Workload}
\label{sec:sorting-eval}

We compare FCFS (the original order) with six simple sorts (ascending and descending by prompt, decode, and total length). One of them, \texttt{decode\_asc}, is \emph{shortest-job-first} (SJF) by output length, the policy that predictor-based schedulers approximate~\cite{fu2024learningtorank,wu2024fastserve}. We sort by exact output lengths, so it is the strongest form of that baseline. The others are six structured algorithms: prompt-, total-, and decode-length zigzag (PLZ, TLZ, DLZ), three-bucket interleave (TBI), KV-budget batch packing (KBP), and balanced stride (BS), described in Appendix~\ref{app:structured}.

\begin{table}[t]
\caption{Thirteen request orderings, ranked by makespan. \texttt{decode\_desc} is the fastest despite the most preempted tokens, and the only ordering whose minimum AI is far above 0.9. Preempt.\ = preempted tokens, AI in FLOPs/Byte. Default setting: 40{,}000 ShareGPT requests, $B{=}600$, $S{=}30{,}000$, $L{=}\infty$.}
\label{tab:reorder-comparison}
\centering
\small
\begin{tabular}{@{}lrrrr@{}}
\toprule
Strategy & Time (s) & Preempt. & Min AI & Avg AI \\
\midrule
\textbf{decode\_desc} & \textbf{2,079} & 3.96M & \textbf{78.7} & 725 \\
decode\_asc (SJF)     & 2,123 & 3.08M & 0.9 & 689 \\
kbp                   & 2,155 & 2.57M & 4.5 & 700 \\
dlz                   & 2,175 & 3.14M & 5.4 & 748 \\
tbi                   & 2,189 & 2.73M & 0.9 & 696 \\
tlz                   & 2,191 & 1.71M & 0.9 & 718 \\
plz                   & 2,191 & 1.89M & 0.9 & 704 \\
total\_desc           & 2,195 & 2.16M & 1.8 & 686 \\
total\_asc            & 2,207 & 1.89M & 0.9 & 653 \\
prompt\_desc          & 2,213 & 1.68M & 0.9 & 649 \\
prompt\_asc           & 2,239 & 1.43M & 0.9 & 674 \\
fcfs                  & 2,288 & 1.55M & 0.9 & 759 \\
bs                    & 2,325 & 1.78M & 0.9 & 764 \\
\bottomrule
\end{tabular}
\end{table}

\texttt{decode\_desc} finishes the 40{,}000-request batch in 2{,}079~s, 9.1\% sooner than FCFS (2{,}288~s) and 2.1\% sooner than the runner-up, SJF (\texttt{decode\_asc}, Table~\ref{tab:reorder-comparison}). It also pays the largest preemption tax of any ordering (3.96M tokens, 20.8\% of all scheduled work), so it finishes first \emph{despite} wasting the most work. We rank orderings by makespan, the offline objective, because overall throughput counts recomputed tokens and so flatters high-preemption orderings. None of the structured algorithms beats the plain sort. The best of them, KBP, cuts preemption to 2.57M tokens but is 3.6\% slower.

\subsection{Analysis: Why Decode-Descending Works}
\label{sec:decode-desc-analysis}

\textbf{Minimum AI is the binding metric.} A single pure-decode step (AI $\approx 1$) occupies the GPU for a full step while doing almost no work. Nine of the thirteen orderings produce at least one step with $\text{AI} = 0.9$, a single request decoding alone. \texttt{decode\_desc} is the only ordering whose minimum stays well above this valley (78.7, while DLZ and KBP reach only 5.4 and 4.5). It does \emph{not} have the highest average AI (FCFS has 759 and BS 764, against its 725), yet it is the fastest: eliminating the valleys, not raising the average, is what shortens the run. Figure~\ref{fig:reorder-ai-cdf} (Appendix~\ref{app:structured}) shows this directly. Under FCFS the distribution of per-step AI has a left tail reaching 0.9, whereas \texttt{decode\_desc} keeps every step above 78, with a \emph{lower} median than FCFS.

The floor comes from three properties of the ordering. \textbf{Persistent decode load:} long-decode requests are admitted first and remain in $\mathcal{R}$ for many steps, so every later prefill has decode work to mix with. \textbf{Steady turnover:} the shorter-decode requests admitted later finish quickly, freeing slots for fresh prefill and preventing the simultaneous completions that create valleys. \textbf{Gradual KV pressure:} the long-decode requests, which have the largest footprints, enter while $\mathcal{R}$ is still sparse and are finishing by the time it is full. DLZ tests the first property directly. It also sorts by decode length but zigzag-folds the list so that each admission window mixes short and long decodes, which dilutes the persistent load, and it is 4.6\% slower than \texttt{decode\_desc} and lifts the floor only to 5.4.

\textbf{Reordering alone is not enough.} The 3.96M preempted tokens are not caused by the order. They come from the admission policy, which admits until the KV cache has already overflowed and then evicts the latest request. No input order can prevent this, so Section~\ref{sec:e-param} changes the policy.

\section{Throttled Admission: The $E$ Parameter}
\label{sec:e-param}

\sys adds one scheduler parameter, $E$, that turns admission from reactive to proactive and removes most of the preemption tax without disturbing the ordering.

\subsection{Definition and Implementation}
\label{sec:e-def}

$E$ is a soft cap on the number of computed tokens whose KV cache resides in HBM, summed over every unfinished request:
\begin{equation}
\label{eq:E-def}
T_{\text{live}}(t) \;=\; \sum_{i \in \mathcal{R}(t) \,\cup\, \mathcal{P}(t)} c_i(t),
\end{equation}
where $\mathcal{P}(t)$ is the set of partially prefilled but paused requests and $c_i(t)$ is the number of tokens of request $i$ whose KV cache is live. The gate enforces the cap \emph{before} admitting a request, instead of evicting after an overflow. For a candidate with $c_i$ prefix-cached prompt tokens and $\Delta_i$ new tokens to schedule this step, it computes the projected total:
\begin{equation}
\label{eq:E-gate}
\text{admit candidate $i$} \;\Leftrightarrow\; T_{\text{live}}(t) + c_i + \Delta_i \;\le\; E.
\end{equation}
When the test fails, the scheduler stops admitting for this step rather than skipping to the next candidate. Under \texttt{decode\_desc}, a smaller candidate just behind a long one would only be preempted shortly after. The running queue is scheduled as usual, and as requests finish and free their KV cache, $T_{\text{live}}$ falls and admission resumes. Setting $E = 0$ disables the gate and recovers upstream vLLM, so $E$ strictly generalizes its policy.

\begin{algorithm2e}[t]
\caption{WAITING-queue loop with $E$ gate (replaces the WAITING half of Algorithm~\ref{alg:vllm_sched})}
\label{alg:e-gate}
\SetAlgoLined
\KwIn{Waiting queue $\mathcal{W}$, current $T_{\text{live}}$, parameters $G, S, B, L, E$, batch $\mathcal{B}$ from running phase, scheduled-token counter $s$}
\For{request $r \in \mathcal{W}$}{
    \If{$|\mathcal{B}| \ge B$ \textbf{or} $s \ge S$}{\textbf{break}\;}
    $c_r \leftarrow$ cached prefix tokens of $r$ \tcp*{from prefix-cache lookup}
    $\Delta_r \leftarrow \min(\text{remaining prompt of }r,\ L,\ S - s)$\;
    \If{$E > 0$ \textbf{and} $T_{\text{live}} + c_r + \Delta_r > E$}{
        \textbf{break} \tcp*{gate trips: stop admitting this step}
    }
    Schedule $\Delta_r$ tokens for $r$; add $r$ to $\mathcal{B}$\;
    $s \leftarrow s + \Delta_r$\;
    $T_{\text{live}} \leftarrow T_{\text{live}} + c_r + \Delta_r$\;
}
\Return $\mathcal{B}$\;
\end{algorithm2e}

In Algorithm~\ref{alg:e-gate}, Line~5 reads the candidate's prefix-cache hits $c_r$, Line~6 computes its new-token count $\Delta_r$, Line~7 tests the projected total against $E$, and Line~8 stops admission on failure, and Line~12 advances $T_{\text{live}}$ by the same $c_r + \Delta_r$. \textbf{Cost:} one addition and one comparison per waiting-queue iteration, since the prefix-cache lookup already exists upstream. \textbf{Conservatism:} the test does not subtract prefix blocks shared with running requests, so it overcounts by at most the shared prefix and errs toward fewer admissions, which matches the gate's goal.

\subsection{$E$ Sweep on the \texttt{decode\_desc} Ordering}
\label{sec:e-sweep}

Table~\ref{tab:E-sweep} holds $E$ constant across the run, with \texttt{decode\_desc} and $B = 600$, $S = 30{,}000$, $L = \infty$. We sweep $E$ down to $0.10\,G$, far below the point where preemption vanishes, so that both sides of the optimum are measured.

\begin{table}[t]
\caption{Makespan, preempted tokens, and minimum AI versus the admission cap $E$ for \texttt{decode\_desc}, where $E{=}0$ disables the gate. Makespan is flat from $E{=}0.30\,G$ to $0.60\,G$, and the near-zero-preemption setting $E{=}0.10\,G$ is the slowest run. Default setting.}
\label{tab:E-sweep}
\centering
\small
\begin{tabular}{@{}rrrrr@{}}
\toprule
$E$ & $E/G$ & Time (s) & Preempt. & Min AI \\
\midrule
0 (off)   & ---  & 2{,}079 & 3.96M & 78.7 \\
14{,}084  & 0.10 & 2{,}400 & 0.03M & 7.2 \\
28{,}169  & 0.20 & 1{,}865 & 0.11M & 13.4 \\
\textbf{42{,}254}  & \textbf{0.30} & \textbf{1{,}824} & 0.66M & 21.4 \\
56{,}339  & 0.40 & 1{,}815 & 1.16M & 30.2 \\
70{,}424  & 0.50 & 1{,}826 & 1.50M & 39.9 \\
84{,}508  & 0.60 & 1{,}803 & 1.63M & 47.7 \\
126{,}763 & 0.90 & 1{,}881 & 2.35M & 79.1 \\
\bottomrule
\end{tabular}
\end{table}

\textbf{A moderate $E$ gives a large improvement.} At $E^\star = 42{,}254 \approx 0.30\,G$, makespan falls from 2{,}079~s to 1{,}824~s ($-12.3\%$) and preempted tokens from 3.96M to 0.66M ($-83\%$). Every $E$ in $[0.30\,G,\, 0.60\,G]$ finishes within 1.2\% of the best (run-to-run noise), so we keep $E^\star = 0.30\,G$, the tightest point of this basin.

\textbf{Nearly eliminating preemption gives the slowest run.} Makespan is U-shaped in $E$ (Figure~\ref{fig:e-ucurve}, Appendix~\ref{app:e}). At $0.90\,G$ the gate rarely fires (2.35M preempted tokens, 1{,}881~s). At $0.10\,G$ it suppresses preemption almost entirely (0.03M tokens) yet runs 15.4\% slower than no gate (2{,}400~s): the running queue becomes too small to mix prefill with decode, and the minimum AI collapses from 78.7 to 7.2, reintroducing the valleys \texttt{decode\_desc} was chosen to avoid (property~(4) of Section~\ref{sec:ai-observations}).

\textbf{$E$ removes wasted work, not useful work.} Useful tokens (scheduled minus preempted) stay at 15.4--15.5M across the sweep, the work these 40{,}000 requests actually require, while wasted recomputation ranges from 3.96M tokens to near zero.

\subsection{Interaction: $E$ with Other Orderings}
\label{sec:e-orthogonal}

\begin{figure}[t]
\centering
\includegraphics[width=\columnwidth]{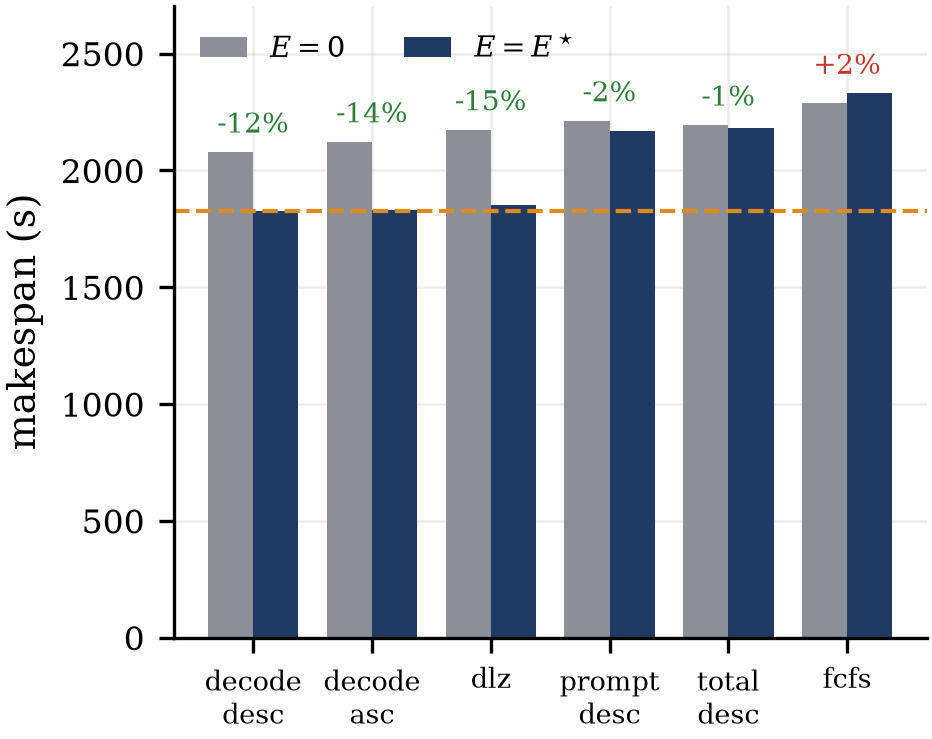}
\caption{Makespan per ordering without the gate ($E{=}0$, gray) and with it ($E^\star{=}42{,}254\approx0.30\,G$, blue), and labels give the change. The gate cuts makespan by 12--15\% for the three high-preemption orderings but slows FCFS by 1.9\%. Dashed amber line: the best result, \sys at 1{,}824~s. Default setting.}
\label{fig:e-orderings}
\end{figure}

Figure~\ref{fig:e-orderings} fixes $E = E^\star$ and varies the order. The benefit of $E$ is proportional to the preemption an ordering creates: the three orderings that over-commit the cache (\texttt{decode\_desc}, \texttt{decode\_asc}, and DLZ, with 17--21\% preemption ungated) each speed up by 12--15\%, whereas FCFS, which has the least preemption to remove, is 1.9\% \emph{slower}, because the gate throttles admissions it did not need to. \texttt{decode\_desc}$+E^\star$ (1{,}824~s) remains the fastest combination we measure, but gated SJF gains 13.8\% and nearly ties it (1{,}830~s): once the gate removes the preemption, the two decode-length sorts differ little. The low-preemption orderings reach zero preemption under $E^\star$ yet stay slower, because their minimum AI stays low (0.9 for FCFS and \texttt{prompt\_desc}, 8.1 for \texttt{total\_desc}). Only the ordering can fill the AI valleys, and only $E$ can remove the wasted work. The best $E$ also varies within a run (loose during warmup and drain, tight in steady state), and Appendix~\ref{sec:e-dynamic} sketches a dynamic policy.

\begin{figure*}[t]
\centering
\includegraphics[width=0.65\textwidth]{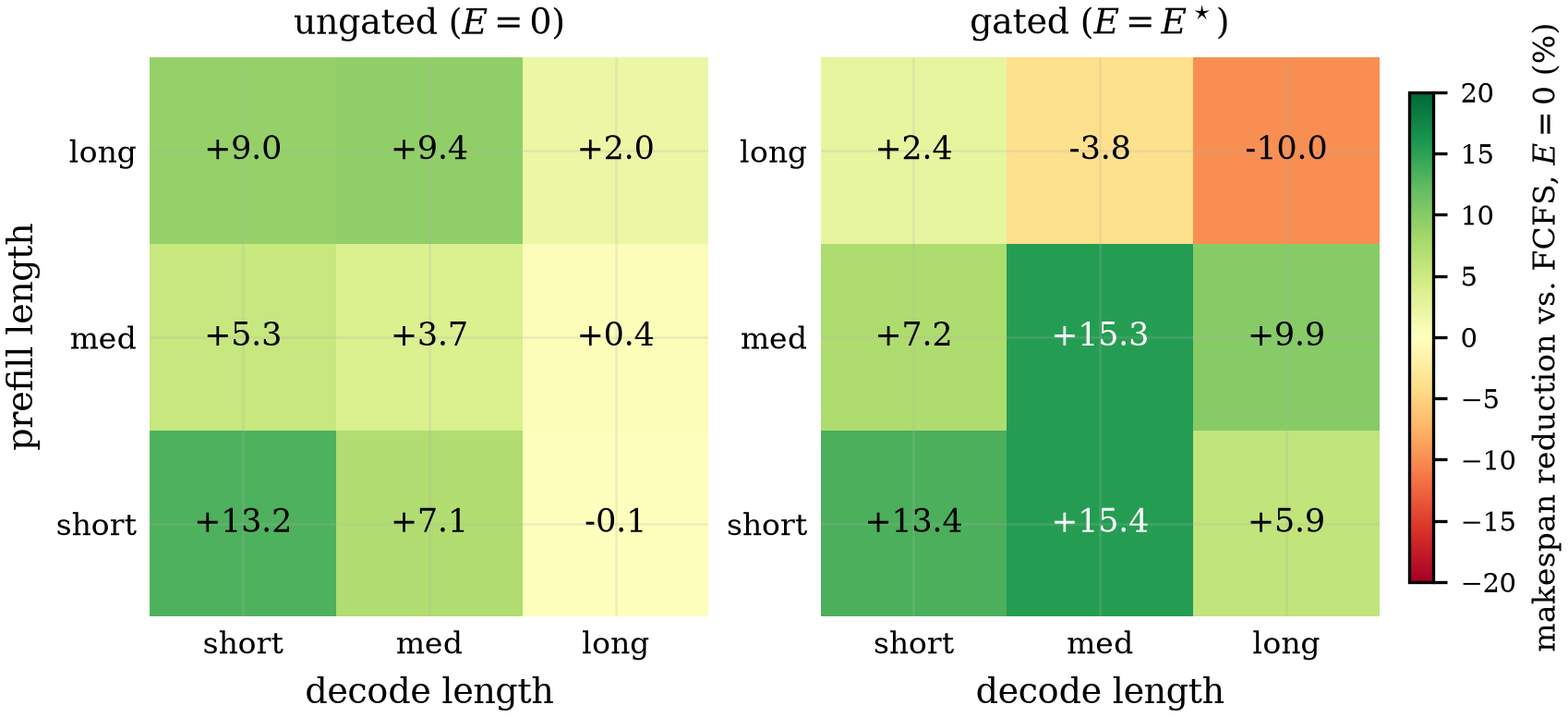}
\caption{Makespan reduction over vLLM's default (FCFS, $E{=}0$) on nine synthetic workloads, by prefill and decode length class, for \texttt{decode\_desc} without the gate (left) and with $E^\star$ (right). Green is a speedup, red a slowdown. The ShareGPT-tuned gate hurts the two long-prompt workloads with medium and long decodes ($-3.8\%$, $-10.0\%$), while the mixed workload \texttt{mix9} (not shown) gains 8.7\%. Default $B$, $S$, $L$, random-word prompts.}
\label{fig:synth-heatmap}
\end{figure*}

\section{Evaluation}
\label{sec:evaluation}

Sections~\ref{sec:param-study}--\ref{sec:e-param} measured each mechanism in isolation. This section asks four end-to-end questions. \textbf{Q1:} how close do reordering and $E$ together come to a compute-saturated ceiling? \textbf{Q2:} how robust is the result to noise in the decode-length predictor? \textbf{Q3:} on which workload shapes do the mechanisms pay off? \textbf{Q4:} does the gain carry over to other models and datasets?

\textbf{Setup.} One NVIDIA A100-PCIe-40GB, Llama-3.1-8B-Instruct in BF16 (Section~\ref{sec:eval-models} repeats the headline comparison on Qwen3-8B and Gemma-3-4B), and vLLM v0.11.0, patched only with AI-profiling instrumentation and the $E$ gate. The workload is 40{,}000 ShareGPT\_V3 requests (mean prompt 222 and mean decode 197 tokens, maximum 1{,}024 and 1{,}853). \textbf{Baselines.} The baselines are vLLM v0.11.0's default scheduler (FCFS order, no gate) and shortest-job-first (SJF) by exact output length, the policy predictor-based schedulers approximate~\cite{fu2024learningtorank}, both at the same $B$, $S$, and $L$. We also compare the other eleven orderings of Section~\ref{sec:reordering}, with and without the gate. \sys changes only the order and the admission test inside the scheduler, so it applies unchanged to other continuous-batching engines. \textbf{Metrics.} The headline comparisons (Q1, Q4) report \emph{end-to-end time}, the wall-clock time to finish the batch excluding engine start-up. Elsewhere we report makespan in GPU time (Section~\ref{sec:param-study}) and \emph{preempted tokens}. End-to-end gains are 0.1--2.7 points smaller than GPU-time gains, because every step also carries CPU-side scheduling and sampling and the gated runs take more steps. Our per-step instrumentation adds at most 0.7\% to end-to-end time.

\subsection{Q1: End-to-End Gain and Distance to the Oracle}
\label{sec:eval-reorder}

\sys (\texttt{decode\_desc}$+E^\star$) finishes the batch in 2{,}129~s end to end, 17.8\% faster than vLLM's default FCFS (2{,}591~s): reordering contributes 8.3\% and the gate a further 10.4\%. In GPU time the gain is 20.3\% (2{,}288~s $\to$ 1{,}824~s). The workload contains $\approx$16.8M tokens of useful work (prompt plus decode), so an oracle that always ran at the fitted sustainable peak of 10{,}748~token/s (Section~\ref{sec:ai-throughput}) would need $\approx$1{,}560~s of GPU time. \sys reaches $1{,}560 / 1{,}824 \approx 86\%$ of this ceiling, up from $1{,}560 / 2{,}288 \approx 68\%$ for FCFS, closing over half of the gap. The strongest prior-work policy, SJF with exact output lengths, is 2.1\% slower than \texttt{decode\_desc} ungated (2{,}123~s GPU time): by admitting the longest decodes last, SJF ends the run with a tail of sparse long decodes, and its minimum per-step AI stays at the 0.9 valley (property~(3) of Section~\ref{sec:ai-observations}). With the gate, SJF nearly ties \sys (1{,}830~s vs.\ 1{,}824~s, Section~\ref{sec:e-orthogonal}), so the ordering's edge over SJF lies in the ungated regime and in its AI floor. The gate lowers \texttt{decode\_desc}'s minimum per-step AI from 78.7 to 21.4, still far above the 0.9 valley (Figure~\ref{fig:e-interaction-cdf}, Appendix~\ref{app:e}): the ordering keeps the floor high, and $E$ removes the wasted work above it.

\subsection{Q2: Robustness to Predictor Noise}
\label{sec:sensitivity}

\begin{figure}[t]
\centering
\includegraphics[width=0.85\columnwidth]{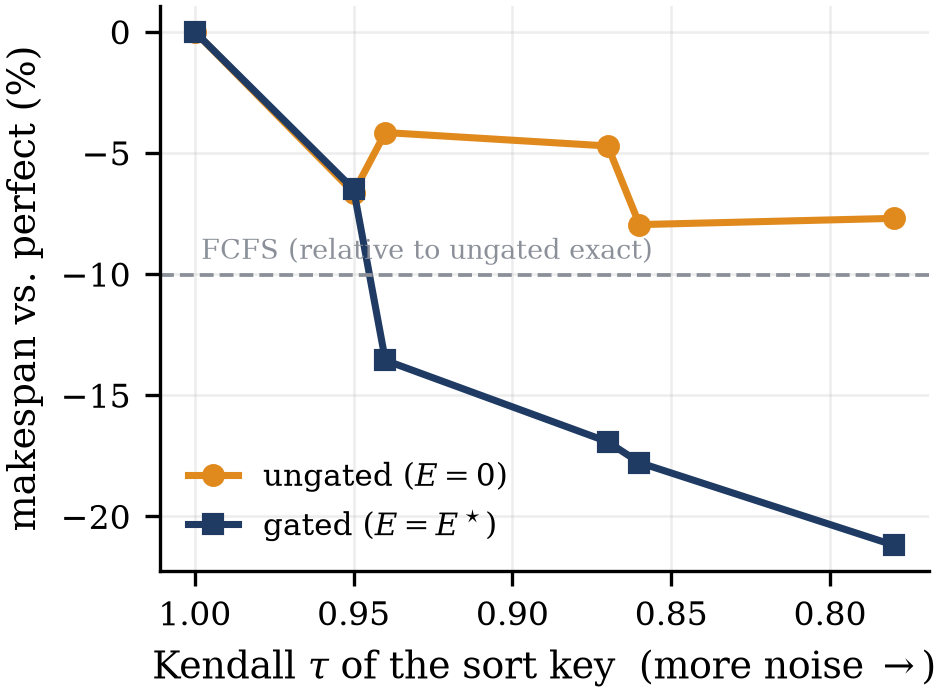}
\caption{Makespan of \texttt{decode\_desc} relative to exact output lengths versus the predictor's Kendall $\tau$, under log-normal noise and quantile bucketing (noise increases to the right). The slowdown stays within 8\% without the gate (amber) and 21\% with it (blue), and both stay faster than FCFS (gated at worst 2{,}211~s vs.\ 2{,}288~s). Each curve is relative to its own exact-length run. Dashed: FCFS relative to the ungated one. Default setting.}
\label{fig:sensitivity}
\end{figure}

We re-run \texttt{decode\_desc} with the sort key drawn from a \emph{degraded} predictor: log-normal multiplicative noise with relative standard deviation $\sigma \in \{10\%, 30\%, 50\%\}$, and coarse quantile bucketing into $K \in \{8, 4\}$ size classes. Figure~\ref{fig:sensitivity} reports makespan against the Kendall rank correlation $\tau$ between the true and degraded orders, ungated and at $E^\star$.

\textbf{The ordering is robust.} Ungated, \texttt{decode\_desc} loses at most 8\% across the whole noise range. Even at $\tau = 0.78$ ($\sigma = 50\%$) it still finishes ahead of FCFS (2{,}240~s vs.\ 2{,}288~s), and a four-bucket predictor ($\tau = 0.87$), which discards all ordering within a class, costs only 5\%. The sort needs only the coarse rank of decode lengths, and rank survives heavy noise on a long-tailed distribution.

\textbf{The tuned gate is more fragile.} At $E^\star$ the degradation reaches 21\% at $\sigma = 50\%$, because $E^\star$ was tuned with accurate lengths and a noisy key both mis-orders admissions and mis-feeds the gate. Gated is never slower than ungated under the same noise and still beats FCFS at every noise level (at worst 2{,}211~s), but $E$ should be set conservatively when the predictor is weak.

\subsection{Q3: Robustness to Workload Shape}
\label{sec:eval-synthetic}

We build synthetic workloads that vary prompt and decode length independently across three classes each (short, medium, long), giving nine homogeneous combinations, plus \texttt{mix9}, a uniform mixture of all nine that is closest in spirit to a real trace. Prompts are random-word text, so prefix caching cannot collapse the prefill work. Figure~\ref{fig:synth-heatmap} shows the makespan reduction over vLLM's default FCFS of \texttt{decode\_desc}, ungated and at $E^\star$.

\textbf{Ordering pays off on heterogeneous decode lengths.} Ungated, \texttt{decode\_desc} gains 2.0--13.2\% on seven of the nine cells. On uniform-long-decode workloads (\texttt{pmdl}, \texttt{psdl}) it is within 0.4\% of FCFS: when every request decodes for a similar length, admitting the ``long'' ones first is nearly a no-op. On \texttt{mix9}, ordering alone yields only 2.4\%, because its benefit is buried under a 33.1\% preemption tax. The gate cuts the tax to 2.8\%, and the combination is 8.7\% faster than FCFS.

\textbf{A ShareGPT-tuned $E^\star$ backfires on long prompts.} With $E^\star$, \sys gains 5.9--15.4\% on all six cells with short or medium prompts but loses 3.8\% and 10.0\% on the long-prompt cells with medium and long decodes (\texttt{pldm}, \texttt{pldl}). A cap counted in tokens admits fewer requests as requests grow, and too few remain to keep steps full. arXiv shows the same effect (Section~\ref{sec:eval-models}): $E$ should scale with request length, which is the empirical case for an adaptive $E$.

\subsection{Q4: Generality Across Models}
\label{sec:eval-models}

\begin{table}[t]
\caption{End-to-end time of FCFS, \texttt{decode\_desc}, and \sys on three models (lower is better). Gain = \sys over FCFS, Preempt.\ cut = reduction in preempted tokens from adding $E^\star$ to \texttt{decode\_desc}. $E^\star = 0.30\,G$ per model, other settings as in Setup.}
\label{tab:models}
\centering
\footnotesize
\setlength{\tabcolsep}{2.5pt}
\begin{tabular}{@{}lrrrrr@{}}
\toprule
 & \multicolumn{3}{c}{End-to-end time (s)} & & Preempt. \\
\cmidrule(lr){2-4}
Model & FCFS & decode\_desc & \sys & Gain & cut \\
\midrule
Llama-3.1-8B & 2,591 & 2,375 & \textbf{2,129} & 17.8\% & 83\% \\
Qwen3-8B     & 2,747 & 2,535 & \textbf{2,210} & 19.6\% & 86\% \\
Gemma-3-4B   & 2,064 & 2,020 & \textbf{1,983} & 3.9\% & 80\% \\
\bottomrule
\end{tabular}
\end{table}

\textbf{The gain carries over to Qwen3-8B but is small on Gemma-3-4B.} Table~\ref{tab:models} repeats the headline comparison with $B$, $S$, and $L$ unchanged and $E^\star$ rescaled to each model's KV capacity. \sys finishes 19.6\% faster than FCFS on Qwen3-8B and 3.9\% faster on Gemma-3-4B, against 17.8\% on Llama-3.1-8B, and the gate removes 80--86\% of the preemption on all three. Gemma-3-4B gains little because a fixed per-step cost dominates its step time: a linear fit gives 18.2~ms per step plus 35.5~ms per thousand tokens, against 12.0~ms and 74.9~ms for Llama-3.1-8B, so the recomputation and valley steps that \sys removes are a small share of its run, and the extra steps the gate adds cost more.

\textbf{The gain holds on chat and math datasets, but long prompts need a looser $E$.} On LMSYS-Chat-1M~\cite{zheng2024lmsyschat} and NuminaMath-CoT~\cite{li2024numinamath}, \sys is 12.8--16.0\% faster than FCFS end to end on both 8B models with the same $E^\star$ (Table~\ref{tab:datasets}, Appendix~\ref{app:datasets}). On arXiv summarization~\cite{cohan2018discourse} (893-token prompts), $E^\star$ holds only about 40 requests, and \sys is 5.4--8.3\% \emph{slower} than FCFS. Loosening $E$ to $0.90\,G$ makes it 17.2\% (Llama-3.1-8B) and 17.3\% (Qwen3-8B) faster than FCFS. As in Q3, the right $E$ grows with request length.

\section{Related Work}
\label{sec:related}

\textbf{LLM serving systems.} Continuous batching was introduced by Orca~\cite{yu2022orca} and underlies modern serving systems, including vLLM~\cite{kwon2023vllm}. Sarathi-Serve~\cite{agrawal2024sarathi} manages the throughput--latency tradeoff with chunked prefill (our $L$), while DistServe~\cite{zhong2024distserve}, Splitwise~\cite{patel2024splitwise}, and Mooncake~\cite{qin2024mooncake} disaggregate prefill and decode across hardware, and SGLang~\cite{zheng2024sglang} adds structured programs with extensive prefix sharing. These systems target online latency SLOs. Seesaw~\cite{su2025seesaw} targets offline throughput by switching parallelism between prefill and decode across GPUs, which is complementary to choosing which requests share a step. We use the same substrate but optimize offline makespan, where full workload visibility makes global ordering and proactive admission feasible.

\textbf{Request scheduling and ordering.} Several works prioritize the waiting queue with output length predictors: S3~\cite{jin2024s3} with a DistilBERT bucket regressor, Response Length Perception~\cite{zheng2023response} with self-prediction, Don't Stop Me Now~\cite{shahout2024dontstop} with an embedding-based predictor, and \citet{fu2024learningtorank} with learning-to-rank. FastServe~\cite{wu2024fastserve} preempts long requests with multi-level queues, Llumnix~\cite{sun2024llumnix} rebalances across replicas, and BatchLLM~\cite{zheng2024batchllm} reorders offline batches to maximize prefix sharing. These works reorder for latency or per-request waiting time, most approximating SJF, and keep the preempt-when-full policy. On our offline batch, SJF with exact lengths is 2.1\% slower than \texttt{decode\_desc} (Section~\ref{sec:sorting-eval}). We instead reorder to maximize the \emph{minimum} per-step AI, and the $E$ gate is orthogonal to, and combinable with, any of these predictors.

\textbf{KV cache management and admission control.} PagedAttention~\cite{kwon2023vllm} and vAttention~\cite{prabhu2024vattention} eliminate KV cache fragmentation. Mooncake~\cite{qin2024mooncake} and Preble~\cite{srivatsa2024preble} manage caches across nodes. FlexGen~\cite{sheng2023flexgen} offloads KV state to host memory and disk, and AlpaServe~\cite{li2023alpaserve} schedules across replicas. All of these manage the cache once it is full. $E$ takes a different design point, a soft admission cap that keeps the cache from filling, and is complementary to paging.

\textbf{Roofline analysis.} The roofline model~\cite{williams2009roofline} is standard for characterizing DNN operators, and AI is commonly used to reason about prefill-versus-decode balance. Vidur~\cite{agrawal2024vidur} instead simulates configurations to search scheduler knobs for online serving. We use AI as an explanatory lens on scheduling: we compute per-step AI from the mix a schedule admits and use it to explain why one ordering or admission policy beats another, while reporting only measured results. The survey of \citet{pan2025survey} taxonomizes LLM serving but does not use per-step AI as a scheduling lens.

\section{Discussion}
\label{sec:discussion}

\textbf{Generality.} \sys depends on the workload more than on the model. Reordering pays off only when decode lengths are heterogeneous (Section~\ref{sec:eval-synthetic}), the gate only when the batch would otherwise overflow the cache, and both only when per-token work dominates step time (Gemma-3-4B, Section~\ref{sec:eval-models}). We evaluate three models and four datasets on one GPU type. A larger model or another GPU changes $G$ and the ridge point, which shifts the best $B$ and $E$ but not the tradeoff that sets them, so measuring other GPUs is the most important next step.

\textbf{When $E$ hurts.} A fixed $E$ tuned on ShareGPT makes long-prompt workloads slower than vLLM's default (by up to 10.0\% on synthetic cells and 8.3\% on arXiv) and slows FCFS by 1.9\%, because a cap counted in tokens admits fewer requests as requests grow. On arXiv, a looser $E$ turns the loss into a 17.2\% gain. $E$ must therefore be sized to the workload. A dynamic $E(t)$ that tracks the running queue (Appendix~\ref{sec:e-dynamic}) is the natural fix.

\textbf{Beyond one GPU and offline batches.} Multi-GPU deployments add interconnect traffic that the per-step model must include, and online serving sees only part of the workload, so the ordering can apply only to the current waiting queue.

\section{Conclusion}
\label{sec:conclusion}

Offline batch jobs know their whole workload in advance, yet vLLM schedules them as if they were online. We presented \sys, which uses this knowledge in three places. A closed-form rule sets the batch size within about 1\% of the best setting, decode-length-descending order keeps the minimum per-step AI at 78.7 instead of 0.9, and the $E$ gate removes 83\% of the resulting preemption tax. All three trade AI saturation against wasted recomputation, and the best setting keeps some preemption. Together they finish the batch 17.8\% faster end to end than vLLM's default (19.6\% on Qwen3-8B) and bring GPU time to 86\% of a compute-saturated ceiling. Next, we plan to make $E$ adaptive and to extend \sys to multi-GPU and online serving.

\bibliography{main}

\begin{thebibliography}{30}
\providecommand{\natexlab}[1]{#1}
\providecommand{\url}[1]{\texttt{#1}}
\expandafter\ifx\csname urlstyle\endcsname\relax
  \providecommand{\doi}[1]{doi: #1}\else
  \providecommand{\doi}{doi: \begingroup \urlstyle{rm}\Url}\fi

\bibitem[Agrawal et~al.(2024{\natexlab{a}})Agrawal, Kedia, Mohan, Panwar,
  Kwatra, Gulavani, Ramjee, and Tumanov]{agrawal2024vidur}
Agrawal, A., Kedia, N., Mohan, J., Panwar, A., Kwatra, N., Gulavani, B.~S.,
  Ramjee, R., and Tumanov, A.
\newblock {Vidur}: A large-scale simulation framework for {LLM} inference.
\newblock In \emph{Proceedings of Machine Learning and Systems (MLSys)},
  2024{\natexlab{a}}.

\bibitem[Agrawal et~al.(2024{\natexlab{b}})Agrawal, Kedia, Panwar, Mohan,
  Kwatra, Gulavani, Tumanov, and Ramjee]{agrawal2024sarathi}
Agrawal, A., Kedia, N., Panwar, A., Mohan, J., Kwatra, N., Gulavani, B.~S.,
  Tumanov, A., and Ramjee, R.
\newblock Taming {Throughput-Latency} tradeoff in {LLM} inference with
  {Sarathi-Serve}.
\newblock In \emph{Proceedings of the 18th USENIX Symposium on Operating
  Systems Design and Implementation (OSDI)}, pp.\  117--134,
  2024{\natexlab{b}}.

\bibitem[Cohan et~al.(2018)Cohan, Dernoncourt, Kim, Bui, Kim, Chang, and
  Goharian]{cohan2018discourse}
Cohan, A., Dernoncourt, F., Kim, D.~S., Bui, T., Kim, S., Chang, W., and
  Goharian, N.
\newblock A discourse-aware attention model for abstractive summarization of
  long documents.
\newblock In \emph{Proceedings of the 2018 Conference of the North American
  Chapter of the Association for Computational Linguistics (NAACL)}, 2018.

\bibitem[Feng et~al.(2025)Feng, Huang, Zhang, Liang, Yan, and
  Wu]{feng2025windserve}
Feng, J., Huang, Y., Zhang, R., Liang, S., Yan, M., and Wu, J.
\newblock {WindServe:} efficient {Phase-Disaggregated} {LLM} serving with
  stream-based dynamic scheduling.
\newblock In \emph{Proceedings of the 52nd Annual International Symposium on
  Computer Architecture (ISCA)}, 2025.
\newblock \doi{10.1145/3695053.3730999}.

\bibitem[Fu et~al.(2024)Fu, Zhu, Su, Qiao, Stoica, and
  Zhang]{fu2024learningtorank}
Fu, Y., Zhu, S., Su, R., Qiao, A., Stoica, I., and Zhang, H.
\newblock Efficient {LLM} scheduling by learning to rank.
\newblock \emph{arXiv preprint arXiv:2408.15792}, 2024.

\bibitem[Hamadanian \& Fouladi(2025)Hamadanian and
  Fouladi]{hamadanian2025glinthawk}
Hamadanian, P. and Fouladi, S.
\newblock Glinthawk: A {Two-Tiered} architecture for offline {LLM} inference.
\newblock \emph{arXiv preprint arXiv:2501.11779}, 2025.

\bibitem[Jin et~al.(2023)Jin, Wu, Brooks, and Wei]{jin2024s3}
Jin, Y., Wu, C.-F., Brooks, D., and Wei, G.-Y.
\newblock {S3}: Increasing {GPU} utilization during generative inference for
  higher throughput.
\newblock In \emph{Advances in Neural Information Processing Systems
  (NeurIPS)}, 2023.

\bibitem[Kwon et~al.(2023)Kwon, Li, Zhuang, Sheng, Zheng, Yu, Gonzalez, Zhang,
  and Stoica]{kwon2023vllm}
Kwon, W., Li, Z., Zhuang, S., Sheng, Y., Zheng, L., Yu, C.~H., Gonzalez, J.,
  Zhang, H., and Stoica, I.
\newblock Efficient memory management for large language model serving with
  {PagedAttention}.
\newblock In \emph{Proceedings of the 29th Symposium on Operating Systems
  Principles (SOSP)}, pp.\  611--626, 2023.

\bibitem[Li et~al.(2024)Li, Beeching, Tunstall, Lipkin, Soletskyi, Huang,
  Rasul, Yu, Jiang, Shen, Qin, Dong, Zhou, Fleureau, Lample, and
  Polu]{li2024numinamath}
Li, J., Beeching, E., Tunstall, L., Lipkin, B., Soletskyi, R., Huang, S.~C.,
  Rasul, K., Yu, L., Jiang, A., Shen, Z., Qin, Z., Dong, B., Zhou, L.,
  Fleureau, Y., Lample, G., and Polu, S.
\newblock {NuminaMath}.
\newblock Hugging Face repository, 2024.

\bibitem[Li et~al.(2023)Li, Zheng, Zhong, Liu, Sheng, Jin, Huang, Chen, Zhang,
  Gonzalez, and Stoica]{li2023alpaserve}
Li, Z., Zheng, L., Zhong, Y., Liu, V., Sheng, Y., Jin, X., Huang, Y., Chen, Z.,
  Zhang, H., Gonzalez, J.~E., and Stoica, I.
\newblock {AlpaServe}: Statistical multiplexing with model parallelism for deep
  learning serving.
\newblock In \emph{Proceedings of the 17th USENIX Symposium on Operating
  Systems Design and Implementation (OSDI)}, 2023.

\bibitem[Pan \& Li(2025)Pan and Li]{pan2025survey}
Pan, J. and Li, G.
\newblock A survey of {LLM} inference systems.
\newblock \emph{arXiv preprint arXiv:2506.21901}, 2025.

\bibitem[Patel et~al.(2024)Patel, Choukse, Zhang, Shah, Goiri, Maleki, and
  Bianchini]{patel2024splitwise}
Patel, P., Choukse, E., Zhang, C., Shah, A., Goiri, {\'I}., Maleki, S., and
  Bianchini, R.
\newblock {Splitwise}: Efficient generative {LLM} inference using phase
  splitting.
\newblock In \emph{Proceedings of the 51st Annual International Symposium on
  Computer Architecture (ISCA)}, pp.\  118--132, 2024.

\bibitem[Prabhu et~al.(2025)Prabhu, Nayak, Mohan, Ramjee, and
  Panwar]{prabhu2024vattention}
Prabhu, R., Nayak, A., Mohan, J., Ramjee, R., and Panwar, A.
\newblock vattention: Dynamic memory management for serving {LLMs} without
  {PagedAttention}.
\newblock In \emph{ACM ASPLOS}, 2025.

\bibitem[Qin et~al.(2024)Qin, Li, He, Zhang, Wu, Zheng, and
  Xu]{qin2024mooncake}
Qin, R., Li, Z., He, W., Zhang, M., Wu, Y., Zheng, W., and Xu, X.
\newblock Mooncake: A {KVCache-centric} disaggregated architecture for {LLM}
  serving.
\newblock \emph{arXiv preprint arXiv:2407.00079}, 2024.

\bibitem[Shahout et~al.(2024)Shahout, Malach, Liu, Jiang, Yu, and
  Mitzenmacher]{shahout2024dontstop}
Shahout, R., Malach, E., Liu, C., Jiang, W., Yu, M., and Mitzenmacher, M.
\newblock Don't stop me now: Embedding based scheduling for {LLMs}.
\newblock \emph{arXiv preprint arXiv:2410.01035}, 2024.

\bibitem[Sheng et~al.(2023)Sheng, Zheng, Yuan, Li, Ryabinin, Fu, Xie, Chen,
  Barrett, Gonzalez, Liang, R{\'e}, Stoica, and Zhang]{sheng2023flexgen}
Sheng, Y., Zheng, L., Yuan, B., Li, Z., Ryabinin, M., Fu, D.~Y., Xie, Z., Chen,
  B., Barrett, C., Gonzalez, J.~E., Liang, P., R{\'e}, C., Stoica, I., and
  Zhang, C.
\newblock {FlexGen}: {High-Throughput} generative inference of large language
  models with a single {GPU}.
\newblock In \emph{Proceedings of the 40th International Conference on Machine
  Learning (ICML)}, 2023.

\bibitem[Srivatsa et~al.(2024)Srivatsa, He, Abhyankar, Li, and
  Zhang]{srivatsa2024preble}
Srivatsa, V., He, Z., Abhyankar, R., Li, D., and Zhang, Y.
\newblock Preble: Efficient distributed prompt scheduling for {LLM} serving.
\newblock \emph{arXiv preprint arXiv:2407.00023}, 2024.

\bibitem[Su et~al.(2025)Su, Zhao, Li, Andoorveedu, Jiang, Zhu, Song, Giannoula,
  and Pekhimenko]{su2025seesaw}
Su, Q., Zhao, W., Li, X., Andoorveedu, M., Jiang, C., Zhu, Z., Song, K.,
  Giannoula, C., and Pekhimenko, G.
\newblock {Seesaw}: High-throughput {LLM} inference via model re-sharding.
\newblock In \emph{Proceedings of Machine Learning and Systems (MLSys)}, 2025.

\bibitem[Sun et~al.(2024)Sun, Huang, Zhao, Xiao, Zhang, Li, and
  Lin]{sun2024llumnix}
Sun, B., Huang, Z., Zhao, H., Xiao, W., Zhang, X., Li, Y., and Lin, W.
\newblock Llumnix: Dynamic scheduling for large language model serving.
\newblock In \emph{USENIX Symposium on Operating Systems Design and
  Implementation (OSDI)}, 2024.

\bibitem[Wang et~al.(2023)Wang, Kordi, Mishra, Liu, Smith, Khashabi, and
  Hajishirzi]{wang2023selfinstruct}
Wang, Y., Kordi, Y., Mishra, S., Liu, A., Smith, N.~A., Khashabi, D., and
  Hajishirzi, H.
\newblock {Self-Instruct:} aligning language models with {Self-Generated}
  instructions.
\newblock In \emph{Proceedings of the 61st Annual Meeting of the Association
  for Computational Linguistics (ACL)}, 2023.

\bibitem[Wang et~al.(2024)Wang, Chen, Li, Kang, Fang, Zhou, Zheng, Tang, He,
  Guo, Wang, Wang, Zhou, and Chu]{wang2024burstgpt}
Wang, Y., Chen, Y., Li, Z., Kang, X., Fang, Y., Zhou, Y., Zheng, Y., Tang, Z.,
  He, X., Guo, R., Wang, X., Wang, Q., Zhou, A.~C., and Chu, X.
\newblock {BurstGPT:} a real-world workload dataset to optimize {LLM} serving
  systems.
\newblock \emph{arXiv preprint arXiv:2401.17644}, 2024.

\bibitem[Williams et~al.(2009)Williams, Waterman, and
  Patterson]{williams2009roofline}
Williams, S., Waterman, A., and Patterson, D.
\newblock Roofline: An insightful visual performance model for multicore
  architectures.
\newblock \emph{Communications of the ACM}, 52\penalty0 (4):\penalty0 65--76,
  2009.

\bibitem[Wu et~al.(2023)Wu, Zhong, Zhang, Liu, Liu, Sun, Huang, Liu, and
  Jin]{wu2024fastserve}
Wu, B., Zhong, Y., Zhang, Z., Liu, S., Liu, F., Sun, Y., Huang, G., Liu, X.,
  and Jin, X.
\newblock Fast distributed inference serving for large language models.
\newblock \emph{arXiv preprint arXiv:2305.05920}, 2023.

\bibitem[Yu et~al.(2022)Yu, Jeong, Kim, Kim, and Chun]{yu2022orca}
Yu, G.-I., Jeong, J.~S., Kim, G.-W., Kim, S., and Chun, B.-G.
\newblock Orca: A distributed serving system for {Transformer-Based} generative
  models.
\newblock In \emph{Proceedings of the 16th USENIX Symposium on Operating
  Systems Design and Implementation (OSDI)}, pp.\  521--538, 2022.

\bibitem[Zheng et~al.(2023{\natexlab{a}})Zheng, Chiang, Sheng, Zhuang, Wu,
  Zhuang, Lin, Li, Li, Xing, Zhang, Gonzalez, and Stoica]{zheng2023judging}
Zheng, L., Chiang, W.-L., Sheng, Y., Zhuang, S., Wu, Z., Zhuang, Y., Lin, Z.,
  Li, Z., Li, D., Xing, E.~P., Zhang, H., Gonzalez, J.~E., and Stoica, I.
\newblock Judging {LLM-as-a-Judge} with {MT-Bench} and chatbot arena.
\newblock In \emph{Advances in Neural Information Processing Systems (NeurIPS),
  Datasets and Benchmarks Track}, 2023{\natexlab{a}}.

\bibitem[Zheng et~al.(2024{\natexlab{a}})Zheng, Chiang, Sheng, Li, Zhuang, Wu,
  Zhuang, Li, Lin, Xing, Gonzalez, Stoica, and Zhang]{zheng2024lmsyschat}
Zheng, L., Chiang, W.-L., Sheng, Y., Li, T., Zhuang, S., Wu, Z., Zhuang, Y.,
  Li, Z., Lin, Z., Xing, E.~P., Gonzalez, J.~E., Stoica, I., and Zhang, H.
\newblock {LMSYS-Chat-1M}: A large-scale real-world {LLM} conversation dataset.
\newblock In \emph{International Conference on Learning Representations
  (ICLR)}, 2024{\natexlab{a}}.

\bibitem[Zheng et~al.(2024{\natexlab{b}})Zheng, Yin, Xie, Sun, Huang, Yu, Cao,
  Kozyrakis, Stoica, Gonzalez, Barrett, and Sheng]{zheng2024sglang}
Zheng, L., Yin, L., Xie, Z., Sun, C., Huang, J., Yu, C.~H., Cao, S., Kozyrakis,
  C., Stoica, I., Gonzalez, J.~E., Barrett, C., and Sheng, Y.
\newblock {SGLang:} efficient execution of structured language model programs.
\newblock In \emph{Advances in Neural Information Processing Systems
  (NeurIPS)}, 2024{\natexlab{b}}.

\bibitem[Zheng et~al.(2023{\natexlab{b}})Zheng, Ren, Xue, Luo, Jiang, and
  You]{zheng2023response}
Zheng, Z., Ren, X., Xue, F., Luo, Y., Jiang, X., and You, Y.
\newblock Response length perception and sequence scheduling: An
  {LLM-Empowered} {LLM} inference pipeline.
\newblock In \emph{Advances in Neural Information Processing Systems
  (NeurIPS)}, 2023{\natexlab{b}}.

\bibitem[Zheng et~al.(2024{\natexlab{c}})Zheng, Ji, Fang, Zhou, Liu, and
  Peng]{zheng2024batchllm}
Zheng, Z., Ji, X., Fang, T., Zhou, F., Liu, C., and Peng, G.
\newblock {BatchLLM:} optimizing large batched {LLM} inference with global
  prefix sharing and throughput-oriented token batching.
\newblock \emph{arXiv preprint arXiv:2412.03594}, 2024{\natexlab{c}}.

\bibitem[Zhong et~al.(2024)Zhong, Liu, Chen, Hu, Zhu, Liu, Jin, and
  Zhang]{zhong2024distserve}
Zhong, Y., Liu, S., Chen, J., Hu, J., Zhu, Y., Liu, X., Jin, X., and Zhang, H.
\newblock {DistServe:} disaggregating prefill and decoding for
  goodput-optimized large language model serving.
\newblock In \emph{USENIX Symposium on Operating Systems Design and
  Implementation (OSDI)}, 2024.

\end{thebibliography}
\bibliographystyle{mlsys2025}

\section*{AI Usage Disclosure}

We used Claude (Anthropic), through the Claude Code coding assistant, for writing assistance: editing and condensing drafts of the paper, revising prose for clarity, and converting the manuscript to the conference template. All research ideas, experiment design, experiments, and reported results are the authors' own, and the authors reviewed every AI-assisted edit and take full responsibility for the content of the paper.

\clearpage
\appendix

\section{vLLM Scheduling Step}
\label{app:vllm-step}

\begin{algorithm2e}[h]
\caption{vLLM V1 Scheduling Step}
\label{alg:vllm_sched}
\SetAlgoLined
\KwIn{Running Queue $\mathcal{R}$, Waiting Queue $\mathcal{W}$, Parameters $G, S, B, L$}
\KwOut{Batch $\mathcal{B}$ for current step}
$s \leftarrow 0$\;
$\mathcal{B} \leftarrow \emptyset$\;

\For{queue $Q \in \{\mathcal{R}, \mathcal{W}\}$}{
    \For{request $r \in Q$}{
        \If{$|\mathcal{B}| \ge B$ \textbf{or} $s \ge S$}{
            \textbf{break}\;
        }

        \eIf{$r$ is in Prefill Phase}{
            $rem \leftarrow$ remaining prompt tokens of $r$\;
            $num \leftarrow \min(rem, L, S - s)$\;
            Schedule $num$ tokens for $r$\;
            $s \leftarrow s + num$\;
        }{
            \Comment{Decode Phase}
            Schedule 1 token for $r$\;
            $s \leftarrow s + 1$\;
        }

        Add $r$ to $\mathcal{B}$\;

        \If{Total KV Cache Usage $> G$}{
            Trigger Preemption\;
            Remove $r$ from $\mathcal{B}$\;
            \textbf{break}\;
        }
    }
}
\Return $\mathcal{B}$\;
\end{algorithm2e}

\section{AI Calibration Error}
\label{app:ai}

\begin{figure}[h]
\centering
\includegraphics[width=\columnwidth]{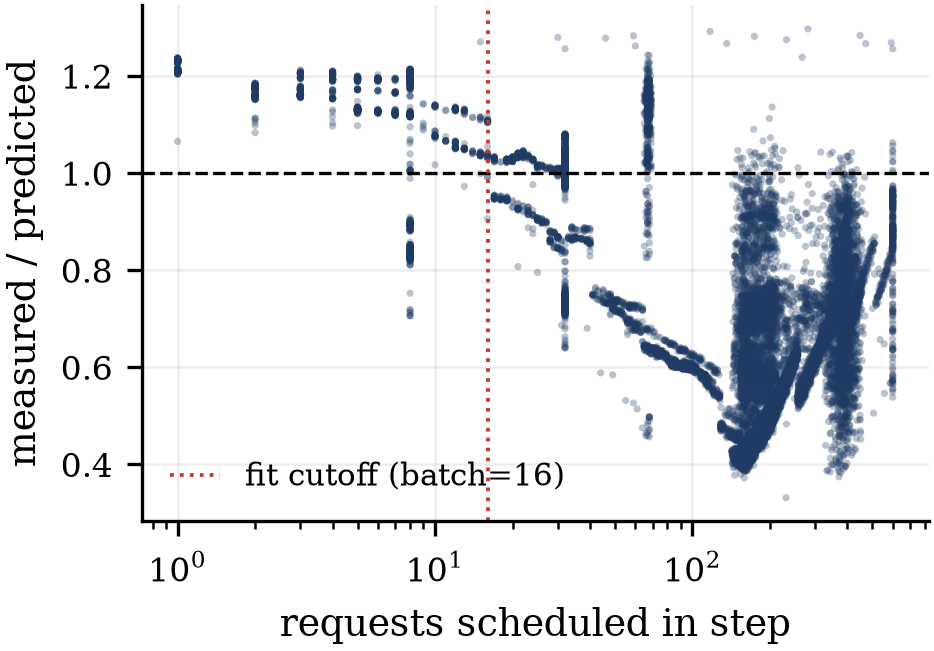}
\caption{Ratio of measured to predicted throughput versus the number of requests in the step. AI underpredicts throughput below about 16 requests and overpredicts it by $2$--$2.5\times$ at 100--500 requests. Same 44{,}280 steps as Figure~\ref{fig:ai-scatter}.}
\label{fig:ai-residual}
\end{figure}

Figure~\ref{fig:ai-residual} plots the ratio of measured to predicted throughput (Equation~\ref{eq:throughput}) against the number of requests scheduled in the step. The ratio is monotone in concurrency across three orders of magnitude: AI \emph{understates} throughput by 15--25\% at 1--8 requests, crosses unity near 16, and falls to 0.4--0.7 at the 100--500-request batches where Sections~\ref{sec:param-study}--\ref{sec:e-param} operate, \emph{overstating} throughput there by $2$--$2.5\times$. The cause is per-sequence work (bookkeeping, kernel launches, attention metadata) that grows with the request count while contributing no FLOPs and few bytes. Across all 44{,}280 steps the fit has $R^2 = -1.52$, meaning it has a larger squared error than always predicting the mean throughput, while the Spearman rank correlation is 0.65. This is why we use AI only to compare schedules (Section~\ref{sec:ai-validation}).

\section{Parameter Study Details}
\label{app:param}

\begin{table}[h]
\caption{Effect of the chunked-prefill threshold $L$ (FCFS order, $B{=}600$, $S{=}30{,}000$, 40{,}000 ShareGPT requests). Smaller $L$ raises preempted tokens and lowers effective throughput despite a higher average AI. Eff.\ Tput counts only tokens that are not later preempted.}
\label{tab:L-effect}
\centering
\footnotesize\setlength{\tabcolsep}{2.5pt}
\begin{tabular}{@{}rrrrrrr@{}}
\toprule
$L$ & Steps & Tokens & Preempt. & Tput (token/s) & Eff.\ Tput & Avg AI \\
\midrule
50       & 21.5k & 21.66M & 5.01M & 7,512 & 5,774 & 889 \\
100      & 21.4k & 21.33M & 4.69M & 7,556 & 5,896 & 883 \\
200      & 21.3k & 20.38M & 3.80M & 7,600 & 6,184 & 848 \\
400      & 21.3k & 19.08M & 2.58M & 7,742 & 6,694 & 796 \\
$\infty$ & 21.2k & 18.15M & 1.56M & 7,983 & 7,296 & 760 \\
\bottomrule
\end{tabular}
\end{table}

\textbf{Chunked-prefill threshold $L$.} Table~\ref{tab:L-effect} varies $L$ with $B = 600$ and $S = 30{,}000$. Comparing the running queue over time for $L = 50$ and $L = \infty$, $L = 50$ produces a larger and more volatile running queue, with frequent spikes above the sustainable level followed by sharp drops due to preemption, whereas $L = \infty$ keeps a smoother, lower queue. The higher average AI at small $L$ (889 vs.\ 760) comes from more diverse batch compositions with many partially prefilled requests, but it is outweighed by the extra preemption, since every preempted request must rebuild its prompt and already-decoded KV state. The effect on effective throughput is monotone in $L$.

\textbf{Batch size $B$ at full scale.} The 40{,}000-request confirmation runs reproduce the plateau of Table~\ref{tab:batch-size}: effective throughput is flat within 0.5\% across $B \in [600, 1{,}000]$ (7{,}213--7{,}231~token/s), while the preempted-token volume climbs monotonically from zero (at $B{=}256$) to 9.6\% of scheduled work (at $B{=}1{,}000$). The heuristic with $\alpha = 1.0$ predicts $B \approx 336$, the onset of preemption, which trades some throughput for zero waste.

\begin{table}[h]
\caption{Parameter guidelines from Section~\ref{sec:param-study}. Only $B$ needs workload-aware tuning.}
\label{tab:param-summary}
\centering
\footnotesize\setlength{\tabcolsep}{3pt}
\resizebox{\columnwidth}{!}{%
\begin{tabular}{@{}lll@{}}
\toprule
Parameter & Recommendation & Rationale \\
\midrule
$B$ & $\alpha \cdot G / \bar{\ell}$, $\alpha \in [1.0, 1.5]$ & Balance saturation vs.\ preemption \\
$S$ & As large as possible & Avoid bottlenecking, no downside \\
$L$ & Unspecified ($\infty$) & Avoid queue overcommitment \\
\bottomrule
\end{tabular}}
\end{table}

\textbf{Summary.} Table~\ref{tab:param-summary} collects the recommendations of Section~\ref{sec:param-study}. They exhaust what the existing knobs offer. The remaining levers, request order and admission policy, are the subjects of Sections~\ref{sec:reordering} and \ref{sec:e-param}.

\section{Structured Reordering Algorithms}
\label{app:structured}

\begin{figure}[h]
\centering
\includegraphics[width=\columnwidth]{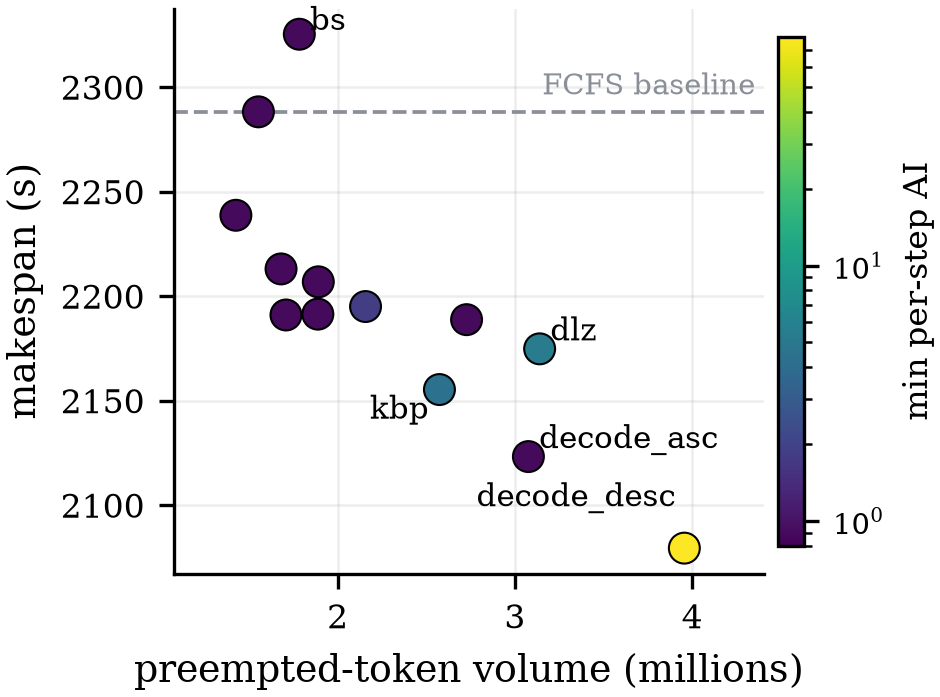}
\caption{Makespan versus preempted tokens for the 13 orderings. Color is the minimum per-step AI (log scale). \texttt{decode\_desc} is the fastest despite the most preemption. Default setting.}
\label{fig:reorder-scatter}
\end{figure}

\begin{figure}[h]
\centering
\includegraphics[width=\columnwidth]{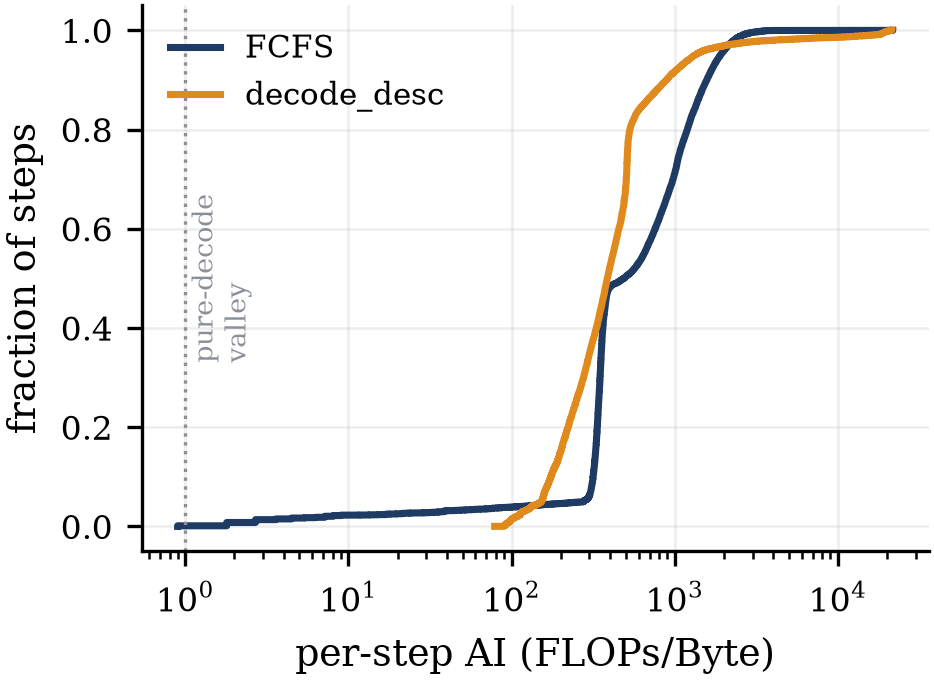}
\caption{Step-count CDF of per-step AI for FCFS and \texttt{decode\_desc}. \texttt{decode\_desc} raises the minimum from 0.9 to 78 without raising the median. Default setting (Table~\ref{tab:reorder-comparison}).}
\label{fig:reorder-ai-cdf}
\end{figure}

The six structured algorithms each target one aspect of the reordering problem, but none beats the plain \texttt{decode\_desc} sort (Figure~\ref{fig:reorder-scatter}).

\textbf{PLZ and TLZ} (prompt- and total-length zigzag) interleave short and long requests by prompt or total length to diversify each admission window. Both finish in 2{,}191~s, faster than FCFS but with an unchanged minimum AI of 0.9: they diversify prompt lengths but do not prioritize decode length, and it is sustained decode load that fills the valleys.

\textbf{DLZ} (decode-length zigzag), which we add in this work, sorts by predicted decode length and zigzag-folds the sorted list so that each window of roughly $B$ consecutive requests mixes short and long decodes. It lifts the minimum AI off the valley (5.4 vs.\ 0.9) and induces less preemption than \texttt{decode\_desc} (3.14M vs.\ 3.96M tokens), but it is 4.6\% slower (2{,}175~s vs.\ 2{,}079~s), because spreading the long decodes across the queue dilutes the persistent decode load that \texttt{decode\_desc} concentrates at the front.

\textbf{TBI} (three-bucket interleave) finishes in 2{,}189~s by combining prompt-length diversity with decode-length sorting within buckets, but the interleaving disrupts the decode-length order and its minimum AI stays at 0.9.

\textbf{KBP} (KV-budget batch packing) is the best structured algorithm (2{,}155~s, third overall). It packs requests into virtual batches that fit within $G$, reducing preemption relative to \texttt{decode\_desc} (2.57M vs.\ 3.96M tokens), but it is 3.6\% slower, because the bin-packing constraint fragments the decode-length order and only partially lifts the minimum AI (4.5).

\textbf{BS} (balanced stride) is the slowest ordering (2{,}325~s). Uniform mixing across stride positions ignores decode length and leaves the minimum AI at 0.9.

\section{$E$ Gate Details}
\label{app:e}

\begin{figure}[h]
\centering
\includegraphics[width=\columnwidth]{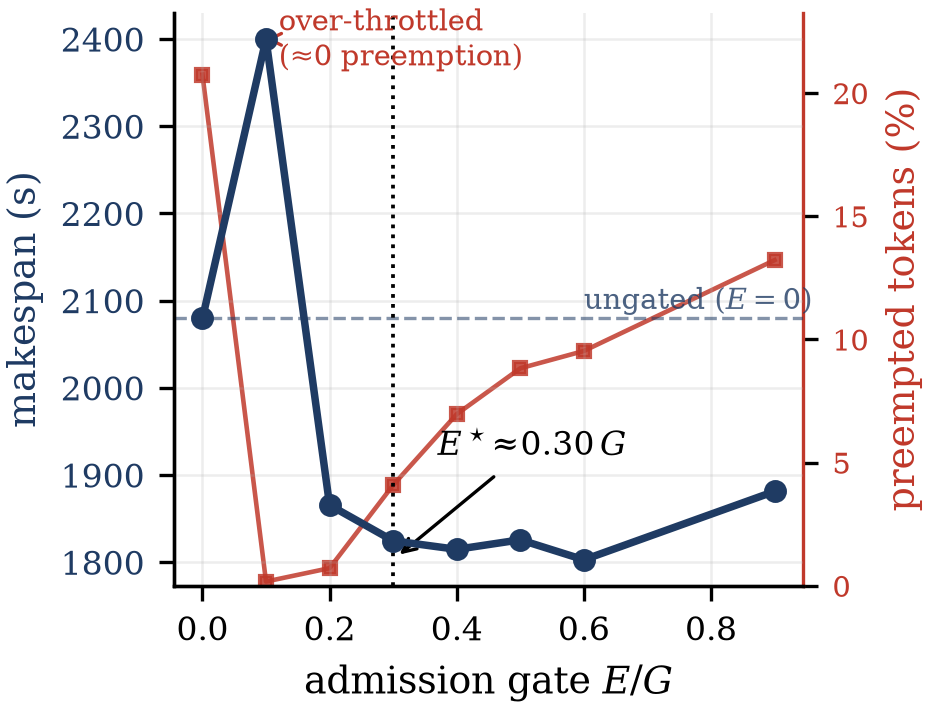}
\caption{Makespan (blue, left axis) and preempted tokens (red, right axis) versus $E$ for \texttt{decode\_desc}. Makespan is flat from $0.30\,G$ to $0.60\,G$ (arrow: $E^\star\approx0.30\,G$), and the near-zero-preemption setting $0.10\,G$ is slower than no gate (dashed). Default setting.}
\label{fig:e-ucurve}
\end{figure}

\begin{figure}[h]
\centering
\includegraphics[width=\columnwidth]{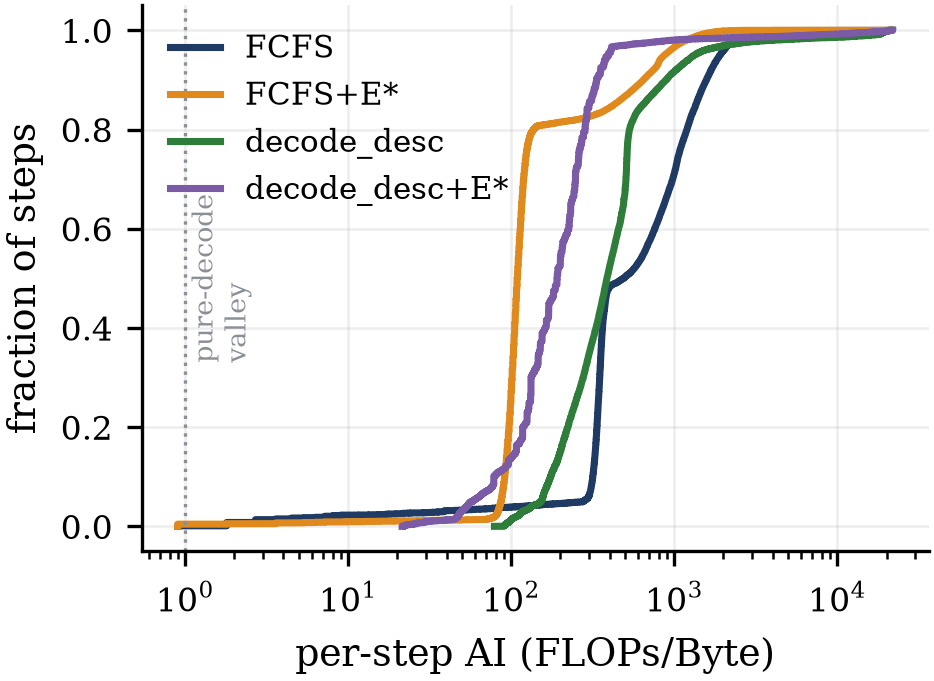}
\caption{Step-count CDF of per-step AI with and without the gate. \texttt{decode\_desc} raises the minimum from FCFS's 0.9 to 78.7, and adding $E^\star$ lowers it to 21.4, still far above the pure-decode valley. Default setting.}
\label{fig:e-interaction-cdf}
\end{figure}

Figure~\ref{fig:e-ucurve} plots the $E$ sweep of Table~\ref{tab:E-sweep}. Figure~\ref{fig:e-interaction-cdf} shows how the gate changes the per-step AI distribution: the ordering decides whether the left tail stays in the tens (\texttt{decode\_desc}) or reaches 0.9 (every other ordering), and $E$ trims the over-admission that produces immediate preemptions, at the cost of lowering the floor from 78.7 to 21.4.

\textbf{Toward dynamic $E$.}
\label{sec:e-dynamic}
The static-$E$ results bound the achievable improvement from below, because the best admission threshold depends on the running queue, which passes through three phases. In \emph{warmup}, the running queue is empty and the goal is to build the long-decode persistent load quickly. Early admissions cannot cause preemption, so a high $E$ (or no gate) fits. In \emph{steady state}, the queue is dense and $T_{\text{live}}$ is near $G$, so every admission is a preemption candidate and a tighter $E$ (in the $0.30$--$0.60\,G$ basin) suppresses preemption while keeping enough requests to mix prefill with decode. In the \emph{drain}, the waiting queue is short and the last requests must be admitted promptly to avoid an under-utilized tail, so the gate can loosen again. A natural realization is a piecewise $E(t)$ keyed on the step index or on a measured signal such as $|\mathcal{W}|$ or $T_{\text{live}}/G$, and the gate test becomes $T_{\text{live}}(t) + c_i + \Delta_i \le E(t)$ with no other change. The open questions are which state the policy should depend on and how aggressively it should taper.

\section{Cross-Model and Cross-Dataset Results}
\label{app:datasets}

\begin{table}[h]
\caption{End-to-end time (s) of FCFS, \texttt{decode\_desc}, and \sys across models and datasets, with $E^\star = 0.30\,G$ per model. Mean prompt / decode length in Llama-3.1-8B tokens.}
\label{tab:datasets}
\centering
\footnotesize\setlength{\tabcolsep}{3pt}
\begin{tabular}{@{}llrrrr@{}}
\toprule
Dataset & Model & FCFS & dd & \sys & Gain \\
\midrule
ShareGPT    & Llama-3.1-8B & 2,591 & 2,375 & 2,129 & 17.8\% \\
(222 / 197) & Qwen3-8B     & 2,747 & 2,535 & 2,210 & 19.6\% \\
            & Gemma-3-4B   & 2,064 & 2,020 & 1,983 & 3.9\% \\
\midrule
LMSYS       & Llama-3.1-8B & 1,893 & 1,773 & 1,604 & 15.3\% \\
(86 / 194)  & Qwen3-8B     & 2,002 & 1,942 & 1,686 & 15.8\% \\
            & Gemma-3-4B   & 1,542 & 1,534 & 1,533 & 0.6\% \\
\midrule
NuminaMath  & Llama-3.1-8B & 4,348 & 4,193 & 3,791 & 12.8\% \\
(83 / 413)  & Qwen3-8B     & 4,884 & 4,640 & 4,103 & 16.0\% \\
            & Gemma-3-4B   & 3,759 & 3,721 & 3,738 & 0.6\% \\
\midrule
arXiv       & Llama-3.1-8B & 6,826 & 6,088 & 7,194 & $-5.4$\% \\
(893 / 227) & Qwen3-8B     & 6,981 & 6,231 & 7,561 & $-8.3$\% \\
            & Gemma-3-4B   & 4,723 & 4,700 & 4,878 & $-3.3$\% \\
\bottomrule
\end{tabular}
\end{table}

Table~\ref{tab:datasets} repeats the comparison of Table~\ref{tab:models} on three more datasets, each sampled to 40{,}000 requests: LMSYS-Chat-1M (first English user turn and reply), NuminaMath-CoT (problem and solution), and arXiv summarization (article truncated to 900 tokens and abstract). The ShareGPT rows are profiler-free runs, and the others come from runs with our per-step instrumentation, which adds at most 0.7\% to end-to-end time. With the ShareGPT-derived $E^\star$, both 8B models gain 12.8--19.6\% on the three chat and math datasets, and Gemma-3-4B gains at most 3.9\% everywhere (Section~\ref{sec:eval-models}). On arXiv, the requests average about 1{,}120 tokens, so $E^\star$ holds only about 40 of them. Preemption drops to zero but the steps become sparse, and the gate alone costs 17--19\%. Loosening $E$ recovers the gain: on Llama-3.1-8B, \sys takes 5{,}747~s at $E = 0.60\,G$ and 5{,}650~s at $0.90\,G$, 15.8\% and 17.2\% faster than FCFS. On Qwen3-8B, it takes 6{,}051~s and 5{,}772~s, 13.3\% and 17.3\% faster, and Gemma-3-4B gains 3.8\% at $0.60\,G$ (4{,}545~s). On the chat and math datasets, $E = 0.60\,G$ finishes within $\pm$4.4\% of $E^\star$ in makespan on every model--dataset pair we ran: it is slightly slower on LMSYS-Chat-1M (short replies) and about 4\% faster on NuminaMath-CoT (long solutions), consistent with the right $E$ growing with request length.

\end{document}